%% file: Paper.tex
\pdfoutput=1
\documentclass[10pt,a4paper]{article}
\usepackage{audit_paper}

\anonymousfalse
\newcommand{\PaperAuthorName}{Yang Xiao}
\newcommand{\PaperAuthorAffiliation}{Sichuan University}
\newcommand{\PaperAuthorEmail}{yangx64519@gmail.com}
\newcommand{\PaperRepoURL}{https://github.com/Jacky628/EdgeRock}

\ifanonymous
  \hypersetup{
    pdftitle={Auditing and Extending Constant-Memory Hybrid Reasoning Models: Theory, Intervention-Based Diagnostics, and Transactional Serving on EdgeRock-4B},
    pdfauthor={Anonymous Authors}
  }
\else
  \hypersetup{
    pdftitle={Auditing and Extending Constant-Memory Hybrid Reasoning Models: Theory, Intervention-Based Diagnostics, and Transactional Serving on EdgeRock-4B},
    pdfauthor={\PaperAuthorName}
  }
\fi

\begin{document}

\ifanonymous
  \maketitlebar
    {Auditing and Extending Constant-Memory Hybrid Reasoning Models:\\Theory, Intervention-Based Diagnostics, and Transactional Serving on EdgeRock-4B}
    {\textbf{Anonymous Authors}\\{\small Paper under double-blind review}}
    {}
\else
  \maketitlebar
    {Auditing and Extending Constant-Memory Hybrid Reasoning Models:\\Theory, Intervention-Based Diagnostics, and Transactional Serving on EdgeRock-4B}
    {%
      \textbf{\PaperAuthorName}\\
      {\small \PaperAuthorAffiliation}\\
      {\small \texttt{\PaperAuthorEmail}}
    }
    {%
      {\sffamily\footnotesize Code \& Audit Artifacts: \texttt{\PaperRepoURL}\par}%
    }
\fi

\begin{abstract}
\noindent We audit EdgeRock-4B, a hybrid reasoning model with bounded
per-sequence history. We account for $372{,}310{,}272$ RMA
parameters and $97.76$ MiB of persistent history under the audited
16-bit recurrent-state configuration. For immutable scores we
derive a top-$K$ merge invariant and a nondecreasing full-bank
threshold. We characterize null-slot mass and the absence of an
LM gradient through discrete index selection alone. In five paired CPU runs on synthetic labels, auxiliary ranking improved held-out ranking accuracy by a mean of $47.17$ percentage points after 25 updates. We provide intervention probes for variable binding. Reanalysis of 29 published
benchmarks yields eight gains and 21 declines, without isolating
the effect of RMA. On one H100, median output rates were
$205.04$ and $8{,}026.03$ tokens/s at batch sizes 1 and 512
for the $4\mathrm{K}+2\mathrm{K}$ workload. One HTTP comparison
gave a cold-to-warm latency ratio of $1.26$. In a separate
unequal-length trial, speculative decoding had higher observed
decode cost per emitted token. Full-scale retraining and
mechanism attribution on the published binding set remain open.
\end{abstract}

\input{audit_sections/01_introduction.tex}
\input{audit_sections/02_background_and_audit.tex}
\input{audit_sections/03_theory_and_extensions.tex}
\input{audit_sections/04_capability_and_diagnostics.tex}
\input{audit_sections/05_serving_protocols.tex}
\input{audit_sections/06_h100_evaluation.tex}
\input{audit_sections/07_related_discussion_conclusion.tex}
\input{audit_sections/references.tex}

\clearpage
\appendix
\input{audit_sections/appendix_a_theory_and_training.tex}
\input{audit_sections/appendix_b_diagnostics_and_stats.tex}
\input{audit_sections/appendix_c_serving_and_ledger.tex}
\input{audit_sections/appendix_d_h100_receipts.tex}

\end{document}

%% file: audit_sections/01_introduction.tex
\section{Introduction}
\label{sec:intro}

Long reasoning traces stress both the storage and the bandwidth of a decoder. With a conventional full-attention KV cache~\cite{transformer}, the number of cached positions grows with the prompt and generated lengths. Bounding that cache changes the scientific question: which evidence survives, how is it used, and what state must a serving system preserve to continue generation?

EdgeRock-4B~\cite{ji2026edgerock} provides a concrete case. It retains 24 Gated DeltaNet layers from Qwen3.5-4B~\cite{qwen35} and replaces eight full-attention layers with parallel sliding-window attention and Rock Memory Anchors (RMA). Ji et al.\ report $82.9\%$ mean pass@1 on AIME 2024--2026. Their distant-memory experiment reduces query accuracy from $94.1\%$ to $0.4\%$ when all eight RMA outputs are disabled at inference. The experiment tests a trained checkpoint. It leaves open how a different training procedure or memory design would perform.

We separate four questions and the evidence available for each.
\begin{enumerate}
\item \textbf{What is bounded?} Sections~\ref{sec:background} and~\ref{sec:theory} distinguish persistent history from peak allocation. We analyze immutable-score selection, full-bank thresholds, and the conditions under which increasing occupancy reduces the null weight.
\item \textbf{How can the scorer learn?} Hard indices alone provide no pathwise gradient to an isolated scorer. We compare two training objectives under matched initializations using known synthetic anchors. We also specify four optional extension families for future quality studies.
\item \textbf{What do published scores identify?} Section~\ref{sec:capability-diagnostics} reanalyzes 29 published comparisons and describes intervention signatures. The architecture, parameter count, and post-training all changed. Aggregate differences cannot separate these effects.
\item \textbf{What must serving preserve?} Sections~\ref{sec:serving} and~\ref{sec:h100} describe prefix snapshots and speculative rollback. We analyze archived H100 measurements under explicit workload and timing conventions, including a trial with unequal output lengths.
\end{enumerate}

%% file: audit_sections/02_background_and_audit.tex
\section{Background and Programmatic Audit of EdgeRock-4B}
\label{sec:background}

\subsection{Baseline Hybrid Architecture of Ji et al.\ (2026)}
\label{sec:edgerock-baseline}

To ground our theoretical and systems analysis, we first summarize the baseline EdgeRock-4B architecture introduced by Ji et al.~\cite{ji2026edgerock}. Starting from the 32-layer Qwen3.5-4B multimodal backbone~\cite{qwen35} ($D=2{,}560$, SwiGLU FFN width $9{,}216$, vocabulary $248{,}320$), Ji et al.\ preserve the 24 Gated DeltaNet (GDN)~\cite{gateddeltanet} layers ($32$ value heads of $128\times 128$ matrices plus width-4 causal convolutions) and replace all eight full-attention layers at indices $\mathcal L_{\mathrm{RMA}}=\{3,7,11,15,19,23,27,31\}$ with a parallel $W=1{,}024$ sliding-window attention (SWA) and Rock Memory Anchor (RMA) block:
\begin{equation}
\bigl[\mathrm{GDN},\ \mathrm{GDN},\ \mathrm{GDN},\ \mathrm{SWA}_{1024}\parallel\mathrm{RMA}\bigr]\times 8.
\label{eq:layer-pattern}
\end{equation}
Let $t\in\{0,1,\ldots\}$ denote the logical valid-token ordinal and $b(t)=\lfloor t/C\rfloor$ the active commit block ($C=256$). Prior to token $t$, the coupled persistent continuation state and transition are
\begin{equation}
\mathcal H_t = (\mathcal R_t,\mathcal L_t,\mathcal M_{b(t)},\mathcal C_t,\pi_t), \qquad
(y_t,\mathcal H_{t+1}) = F_\theta(x_t,\mathbf p_t,\mathcal H_t),
\label{eq:history-state}
\end{equation}
where $\mathcal R_t$ holds 24 GDN states, $\mathcal L_t$ holds eight SWA KV rings, $\mathcal M_{b(t)}$ stores the committed RMA banks fixed across block $b(t)$, $\mathcal C_t$ buffers up to $C$ pending candidates, and $\pi_t$ records validity, positions, and block occupancy. Within each layer $l\in\mathcal L_{\mathrm{RMA}}$, letting $u_t=\mathrm{Norm}_{\mathrm{mem}}(h_t)$, an independent residual SwiGLU writer~\cite{glu} encodes storage vectors $w_t$ while a bottleneck scorer ($2560\to 256\to 4$) assigns FP32 priorities $a_t\in\mathbb R^4$ across $G=4$ KV groups ($H=16$ query heads, $d=256$, partial RoPE~\cite{roformer} on $64/256$ dimensions with $\theta=10^7$):
\begin{equation}
w_t = u_t+W_{\mathrm{down}}\!\left[\mathrm{SiLU}(W_{\mathrm{gate}}u_t)\odot W_{\mathrm{up}}u_t\right], \qquad
a_t = W_{a,2}\,\mathrm{SiLU}(W_{a,1}u_t),
\label{eq:writer}
\end{equation}
\begin{equation}
\bar q_{t,h} = \operatorname{RMS}_{\gamma_Q}(W_{Q,h}u_t),\quad
q_{t,h} = R(\mathbf p_t)\bar q_{t,h},\quad
k_{t,g} = R(\mathbf p_t)\operatorname{RMS}_{\gamma_K}(W_{K,g}w_t),\quad
v_{t,g} = W_{V,g}w_t.
\label{eq:memory-qkv}
\end{equation}
At each logical boundary $t+1\equiv 0\pmod C$, pending block $\mathcal C_{b,g}=\{(k_{t,g},v_{t,g},a_{t,g},t):t\in\mathcal B_b\}$ merges with $\mathcal M_{b,g}$ via deterministic descending-score (earlier-position tie-break) selection:
\begin{equation}
\mathcal M_{b+1,g} = \operatorname{TopK}_{a_g}\!\bigl(\mathcal M_{b,g}\cup\mathcal C_{b,g};K\bigr),\qquad \mathcal M_{0,g}=\varnothing.
\label{eq:commit-update}
\end{equation}
During block $b$, head $h$ mapped to group $g(h)$ reads valid committed indices $\mathcal I_{b,g(h)}$ ($n_{b,g(h)}\le K$) augmented with a fixed null slot ($\ell_0=0$, value $\mathbf 0$) and a query-conditioned signed output gate:
\begin{align}
e_{t,h} &= \sum_{j\in\mathcal I_{b,g(h)}}
\frac{\exp(q_{t,h}^{\top}k_{j,g(h)}/\sqrt d)}
{1+\sum_{i\in\mathcal I_{b,g(h)}}\exp(q_{t,h}^{\top}k_{i,g(h)}/\sqrt d)}\,v_{j,g(h)}, \nonumber\\
g_{t,h} &= \tanh(s_h)\,2\sigma\!\left(\frac{\bar q_{t,h}^{\top}b_h}{\sqrt d}+c_h\right), \qquad
\mathrm{RMA}(h_t,\mathcal M_b) = W_O\operatorname{concat}_{h=1}^{16}(g_{t,h}e_{t,h}).
\label{eq:committed-read}
\end{align}

\subsection{Programmatic Parameter, Four-Tier State, and Checkpoint Audits}
\label{sec:audit-ledger}

Our first contribution is a deterministic programmatic audit (\texttt{run.py audit}) over the released EdgeRock-4B configuration, weights, and runtime kernels that resolves three ambiguities in the original release:

\begin{enumerate}
\item \textbf{Exact RMA parameter overhead ($+372{,}310{,}272$ parameters).} Summing independent $Q,K,V,O$ projections ($209{,}715{,}200$), residual SwiGLU writers ($157{,}286{,}400$), causal admission scorers ($5{,}251{,}072$), and norms/signed gates ($57{,}600$) across all eight hybrid layers yields exactly $46{,}538{,}784$ parameters/layer and $372{,}310{,}272$ total parameters (Table~\ref{tab:audit-summary})—representing $+8.85\%$ parameter capacity over the $4.21\mathrm{B}$ base decoder that must be controlled in architectural ablations (Section~\ref{sec:capability-diagnostics}).
\item \textbf{Memory accounting and precision.} For fixed layer shapes, capacities and batch size, persistent
history is bounded independently of sequence length.
The configured KV capacity and active decode payload are alternative
accounting conventions. The audited optimized CUDA profile selects
BF16 recurrent storage. Other storage modes exist. Peak allocation
includes additional buffers and may vary with prefill length. The architecture fixes the shapes at a given batch size. The optimized path sets \texttt{bf16\_non\_anchor} and accumulates updates in FP32. We use four accounting conventions (Appendix~\ref{app:serving-ledger}):
  \textbf{Tier 1} ($72.00\,\mathrm{MiB}$, $75{,}497{,}472\,\mathrm{B}$): configured attention-KV upper bound ($8\times(W+K+C)\times 4\,\mathrm{KiB}$; $99.1\%$ below $8\,\mathrm{GiB}$ full attention at $256\mathrm{K}$);
  \textbf{Tier 2} ($71.97\,\mathrm{MiB}$, $75{,}464{,}704\,\mathrm{B}$ pure KV): active decode-step attention payload ($W-1=1{,}023$ cached local ring slots + $1{,}024$ committed + $256$ pending);
  \textbf{Tier 3} ($97.76\,\mathrm{MiB}$, $102{,}506{,}680\,\mathrm{B}$ under 16-bit GDN; $121.76\,\mathrm{MiB}$ under FP32 GDN in portable/vLLM/SGLang paths): complete persistent history including $24.00\,\mathrm{MiB}$ GDN recurrent matrices, $1.50\,\mathrm{MiB}$ \texttt{conv1d} states, and $0.29\,\mathrm{MiB}$ selection metadata;
  \textbf{Tier 4} (device allocation): PyTorch allocated/reserved HBM including unquantized BF16 weights ($\approx 8.91\,\mathrm{GiB}$), CUDA Graphs, and workspaces.
\item \textbf{Programmatic MTP weight audit.} Although \texttt{config.json} inherits \texttt{mtp\_num\_hidden\_layers = 1} from Qwen3.5, our checkpoint weight auditor (\texttt{audit\_speculative\_draft\_support}) confirms \texttt{mtp\_weights\_present = False} and \texttt{mtp\_index\_keys\_present = False}: no RMA-adapted multi-token prediction weights ship in the checkpoint, directly constraining speculative decoding (Section~\ref{sec:serving}).
\end{enumerate}

\begin{table}[!htbp]
\centering\footnotesize
\setlength{\tabcolsep}{4.5pt}
\caption{Programmatic audit of EdgeRock-4B (audited from released config, weights, and \texttt{inference\_kernels.py}).}
\label{tab:audit-summary}
\begin{tabularx}{\linewidth}{@{}lrl@{\hspace{10pt}}Yr@{}}
\toprule
Memory / checkpoint audit item & Audited value & \multicolumn{2}{l}{Added RMA parameters ($8$ layers)} & Exact count\\
\midrule
Tier-1 configured attention KV ($W+K+C$) & 72.00\,MiB & \multicolumn{2}{l}{Independent $Q,K,V,O$ projections} & 209,715,200\\
Tier-2 decode KV payload ($W-1+K+C$) & 71.97\,MiB & \multicolumn{2}{l}{Residual SwiGLU writer ($D_{\mathrm{w}}=2{,}560$)} & 157,286,400\\
Tier-3 full history (16-bit / FP32 GDN) & 97.76 / 121.76\,MiB & \multicolumn{2}{l}{Causal scorer ($2560\!\to\!256\!\to\!4$)} & 5,251,072\\
Fast CUDA GDN storage / updates & BF16 / FP32 & \multicolumn{2}{l}{RMSNorms ($24{,}576$) + signed gate ($33{,}024$)} & 57,600\\
\cmidrule(r){1-2}\cmidrule(l){3-5}
\texttt{mtp\_num\_hidden\_layers} / shipped weights & \texttt{1} / \textbf{0 (absent)} & \multicolumn{2}{l}{\textbf{Total added RMA parameters}} & \textbf{372,310,272}\\
\bottomrule
\end{tabularx}
\end{table}

%% file: audit_sections/03_theory_and_extensions.tex
\section{Theoretical Analysis, Scorer Supervision, and RMA Extensions}
\label{sec:theory}

\subsection{Formal Structural Properties and Failure Boundaries}
\label{sec:propositions}

Analyzing Equations~\ref{eq:commit-update}--\ref{eq:committed-read} yields three formal structural properties that govern RMA's parallelizability, retention dynamics, and abstention calibration:

\begin{proposition}[Global History Top-$K$ Invariant and Associativity]
\label{prop:topk-invariant}
Under fixed write-time scores $a_{t,g}$ and earlier-position tie-breaking, $(A,B)\mapsto\operatorname{TopK}_{a_g}(A\cup B;K)$ is associative, and for every block $b\ge 1$,
\begin{equation}
\mathcal M_{b,g}=\operatorname{TopK}_{a_g}\!\left(\bigcup_{r=0}^{b-1}\mathcal C_{r,g};K\right).
\label{eq:history-topk}
\end{equation}
\end{proposition}
\begin{proof}[Proof sketch]
Under the strict total order $\succ$ induced by $(a_{t,g},-t)$, any item discarded from $A$ in $\operatorname{TopK}(A;K)$ is strictly dominated by at least $K$ items in $A$, hence by at least $K$ items in $A\cup B$. Therefore $\operatorname{TopK}(\operatorname{TopK}(A;K)\cup B;K)=\operatorname{TopK}(A\cup B;K)$, giving associativity and Equation~\ref{eq:history-topk} by induction.
\end{proof}
For identical candidates with immutable scores and a common total order, regrouping merges preserves the selected records. The parallel prefix scan has logarithmic merge depth in the number of blocks. This selection result alone gives no guarantee of bitwise equality of neural activations or of invariance under history-dependent rescoring.

\begin{proposition}[Monotone Non-Decreasing Commit Threshold]
\label{prop:threshold-monotonicity}
Once group $g$'s bank fills ($b\ge K/C=4$), let $\tau_{b,g}=\min_{(k,v,a,t)\in\mathcal M_{b,g}} a$. Under static scores, $\tau_{b+1,g}\ge \tau_{b,g}$ for all $b\ge K/C$.
\end{proposition}
\begin{remark}[Boundary of monotonicity]
Proposition~\ref{prop:threshold-monotonicity} proves \emph{non-strict} monotonicity rather than inevitable late-context freezeout: non-stationary neural scores $a_{t,g}$ can rise above $\tau_{b,g}$ on novel segments (unlike i.i.d.\ continuous draws, where the $t$th arrival has probability $\min(1,K/t)$ of entering the running top-$K$ by exchangeability, using one-based indices). However, bursts of high-salience distractors can irreversibly inflate $\tau_{b,g}$ and crowd out quieter premises.
\end{remark}

\begin{proposition}[Full-Bank Null-Slot Mass Dilution]
\label{prop:null-dilution}
With fixed $\ell_0=0$ and $n=|\mathcal I_{b,g(h)}|\ge 1$ committed anchors, $\alpha_{0,t,h}=(1+\sum_{i=1}^n e^{\ell_{ti,h}})^{-1}$. Under uniform logits $\ell_{ti,h}=c$, $\alpha_{0,t,h}=(1+ne^c)^{-1}$ ($1/1025\approx 0.0976\%$ at $n=1{,}024,c=0$); achieving $\alpha_{0,t,h}\ge p\in(0,1)$ requires
\begin{equation}
c \le \log\frac{1-p}{pn},
\label{eq:null-bound}
\end{equation}
yielding thresholds $-\log(1024)\approx-6.9315$ and $-\log(9216)\approx-9.1287$ for $p=0.5$ and $0.9$ at $n=1024$, respectively.
\end{proposition}
\begin{remark}[Dilution vs.\ residual pollution]
For fixed $c$, the null mass vanishes as occupancy grows. If all anchor logits instead equal $-\log n$, the mass remains $1/2$. A small null weight need not imply a large residual contribution: opposing values may cancel and the signed gate may suppress the read. Evaluating actual abstention requires separate behavioral measurements.
\end{remark}

\subsection{Discrete Top-\texorpdfstring{$K$}{K} Gradient Blocking and Post-Hoc Utility Ranking}
\label{sec:scorer-supervision}

\begin{theorem}[Discrete Top-$K$ Gradient Blocking]
\label{thm:grad-blocking}
Under the baseline forward pass (Equations~\ref{eq:commit-update}--\ref{eq:committed-read}), admission scores $a_{t,g}$ affect downstream hidden states solely through the discrete selected index set $\mathcal I_{b,g}$ and do not multiply attention logits or value vectors. Consequently, when the selected indices are locally constant and the scorer parameters have no other path to the loss, $\partial e_{t,h}/\partial a_{\tau,g}=\mathbf 0$ and standard language-modeling backpropagation satisfies $\nabla_{\theta_{\mathrm{adm}}}\mathcal L_{\mathrm{LM}}=\mathbf 0$.
\end{theorem}

A hard index selection supplies no pathwise learning signal to an isolated scorer. Ties can occur at initialization or in finite precision. Detaching the scorer input limits gradients into the backbone. One way to train the scorer is to attach a weighted pairwise loss to its raw scores~\cite{ranknet}:
\begin{align}
\mathcal L_{\mathrm{total}} &= \mathcal L_{\mathrm{LM}} + \lambda_{\mathrm{rank}}\frac{1}{|\mathcal L_{\mathrm{RMA}}|}\sum_{l\in\mathcal L_{\mathrm{RMA}}}\mathcal L_{\mathrm{rank}}^{(l)}, \nonumber\\
\mathcal L_{\mathrm{rank}}^{(l)} &= \frac{1}{|\mathcal P_l|}\sum_{b,g}\sum_{(i,j)\in\mathcal P_{l,b,g}}
(y_{l,b,i,g}-y_{l,b,j,g})\,\operatorname{softplus}\!\Bigl(m - \bigl(a_{l,b,i,g}-a_{l,b,j,g}\bigr)\Bigr),
\label{eq:joint-loss}
\end{align}
over ordered pairs $\mathcal P_{l,b,g}=\{(i,j)\in\mathcal B_b^2 : y_{l,b,i,g}-y_{l,b,j,g}>\epsilon_u\}$ ($m=0.25,\epsilon_u=10^{-4}$). Let $|\mathcal P_l|$ count eligible ordered pairs across examples,
blocks and groups in layer $l$. If valid tokens exist but no pair
qualifies, the layer loss is the mean squared error between scores
and blockwise, groupwise mean-centered utilities over valid tokens.
An empty valid batch contributes zero. Offline utility targets can use future queries with $W_l\le q-i<W_l+H_bC$ ($H_b=4$). Appendix~\ref{app:theory-training} describes four proxies. The controlled experiment below uses synthetic labels instead of these proxies.

\paragraph{Paired synthetic experiment.}
We compared $\lambda_{\rm rank}=0$ and $1$ on a four-layer CPU model ($C=K=4$, $W=8$). For each seed 42--46 we reset the scorer output projection once, copied the resulting model into both arms, and used identical training batches and held-out examples. Each arm took 25 AdamW steps (learning rate $0.02$, weight decay $10^{-4}$, batch size eight, length 24) with the M0 trainable parameter set. The first five blocks each contain one synthetic anchor from a designated token set. On 16 held-out sequences, we compare the group-averaged score of each anchor to three distractors in its block (240 pairs). Retention counts final-bank hits across both KV groups (160 opportunities).

After 25 steps, joint training achieved $100.00\%$ ranking accuracy in all five runs, versus $52.83\%$ (sample SD $12.39$ pp) with LM loss alone. The paired gain was $47.17$ pp (SD $12.39$ pp). Retention reached the four-of-five capacity ceiling of $80.00\%$ versus $20.38\%$ (SD $4.02$ pp). Both scorer weight gradients were absent in every LM-only update. The joint arm had nonzero gradients for both projections on its first update in each run. Other trainable parameters can change the scorer inputs even without scorer gradients. These results establish learnability of a synthetic token cue. They do not measure the quality of the four offline proxies or performance on long-range binding.

\begin{figure}[!tbp]
\centering
\includegraphics[width=\linewidth]{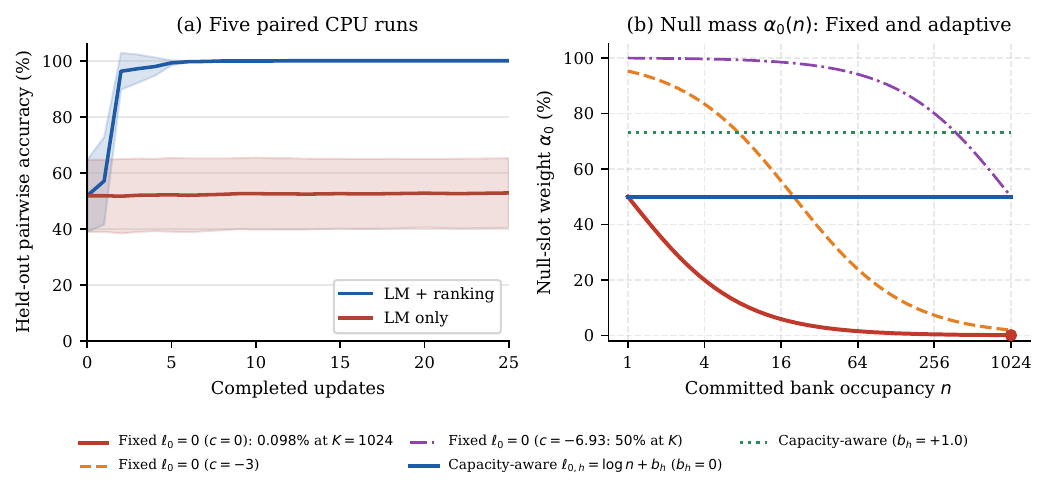}
\caption{(a) Held-out ranking accuracy after a shared initialization. Lines are means over five paired seeds and shading shows one sample standard deviation. (b) Analytical null weights for equal anchor logits $c$. The occupancy-adjusted curves use $c=0$.}
\label{fig:scorer-null}
\end{figure}

\subsection{Backward-Compatible RMA Extensions and Hopper Triton Verification}
\label{sec:extensions}

We group optional changes into four families. Appendix~\ref{app:theory-training} specifies the equations. The default configuration retains the baseline read and write rules.
\begin{enumerate}
\item \textbf{Occupancy-adjusted null logit.} For $n_g>0$ we set $\ell_{0,h}=\log n_g+b_h^{\mathrm{null}}$, with a separate empty-bank branch (Appendix~\ref{app:theory-training}). For zero anchor logits the null probability is $\sigma(b_h^{\mathrm{null}})$. The archived H100 comparison reports maximum absolute BF16 discrepancies of $0.0156$ for indexed prefill and $0.0312$ for four-split decode.
\item \textbf{Quota, age-bias, causal EMA feedback, and block-end admission:} We provide (i) an associative static split $K=K_{\mathrm{long}}+K_{\mathrm{recent}}$ with position deduplication and bidirectional backfill; (ii) prefix-scan-invariant linear age bias $\tilde a_t=a_t+\lambda_{\mathrm{age}}t$ (where query step $t$ cancels in pairwise comparisons); (iii) blockwise causal EMA read-feedback rescoring stored outside the 9 dataclass fields; and (iv) block-end contextualized admission over completed blocks only (zero cross-block leakage).
\item \textbf{Iso-$72\,\mathrm{MiB}$ heterogeneous layer schedules:} Shifting $\Delta=512$ slots between early ($\{3,7,11,15\}$) and late ($\{19,23,27,31\}$) RMA layers maintains $\sum_l W_l=\sum_l K_l=8{,}192$ ($72.00\,\mathrm{MiB}$ Tier-1 KV); we also add serving-layer validation ensuring uniform $W_l$ for external vLLM/SGLang page tables while allowing heterogeneous $K_l$.
\item \textbf{Conditional two-hop retrieval:} For relational chaining over already-retained anchors, an optional rank-$256$ bottleneck updates the \emph{unrotated} query $\bar q_{t,h}^{(2)}=\operatorname{RMS}_{\gamma_{Q2}}(\bar q_{t,h}+\eta_h\Delta\bar q_{t,h}(r_t^{(1)}))$, re-applies $R(\mathbf p_t)$ to read $r_t^{(2)}$ from the same $\mathcal M_{b(t)}$, and outputs $r_t=r_t^{(1)}+\gamma_h r_t^{(2)}$ ($\gamma_h=0$ at init) while committing candidates exactly once per token (verified \texttt{total == 517} on H100 SXM).
\end{enumerate}
These are implementation checks. We have no full-scale retraining results for the extensions.

%% file: audit_sections/04_capability_and_diagnostics.tex
\section{Capability Reanalysis and Intervention-Based Diagnostics}
\label{sec:capability-diagnostics}

\subsection{Domain-Stratified Re-Analysis and Three-Way Confounding}
\label{sec:reanalysis}

\begin{figure}[!tbp]
\centering
\includegraphics[width=\linewidth]{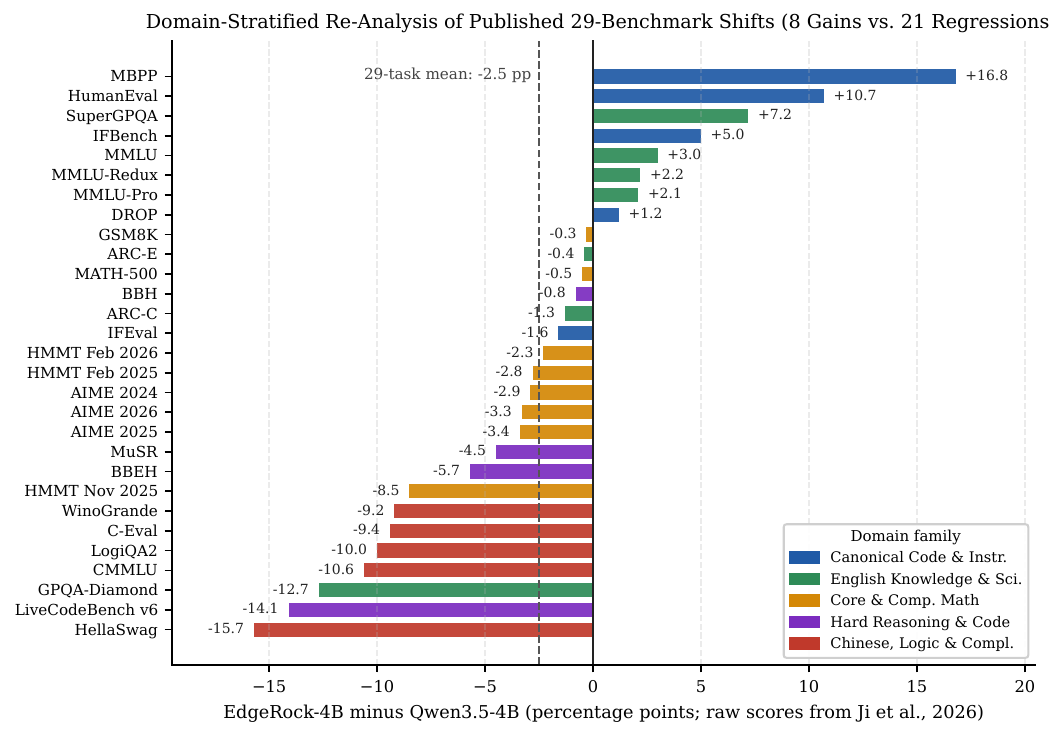}
\caption{\textbf{Our domain-stratified re-analysis of EdgeRock-4B vs.\ Qwen3.5-4B across 29 benchmarks} (raw scores from Ji et al.~\cite{ji2026edgerock}). Gains cluster in canonical Python synthesis, verifiable constraints, and English knowledge, whereas regressions concentrate in Chinese knowledge, logic/completion, graduate science, and coding.}
\label{fig:tradeoffs}
\end{figure}

Ji et al.~\cite{ji2026edgerock} report that EdgeRock-4B reaches $82.9\%$ mean pass@1 on AIME 2024--2026 ($96.3\%$ of Qwen3.5-4B's $86.1\%$, vs.\ $\le 18.8\%$ across 16 bounded-state comparators up to 14B) and $84.9\%$ vs.\ $89.1\%$ ($95.3\%$ ratio) across six single-image VQA benchmarks. However, re-analyzing all 29 published text benchmarks by domain family (Figure~\ref{fig:tradeoffs}; Table~\ref{tab:domain-summary}) reveals that the $-2.5$ pp equal-weight mean shift ($77.2\%$ vs.\ $79.7\%$) masks sharp structural polarization: \textbf{8 benchmarks improve while 21 regress}.

Specifically, canonical function synthesis (MBPP $+16.8$ pp, HumanEval $+10.7$ pp), English multidisciplinary knowledge (SuperGPQA $+7.2$ pp, MMLU $+3.0$ pp, MMLU-Redux $+2.2$ pp, MMLU-Pro $+2.1$ pp), and verifiable instruction constraints (IFBench $+5.0$ pp) show substantial gains, whereas competitive programming (LiveCodeBench v6 $-14.1$ pp), graduate science (GPQA-Diamond $-12.7$ pp), Chinese knowledge (CMMLU $-10.6$ pp, C-Eval $-9.4$ pp), formal logic (LogiQA2 $-10.0$ pp), and commonsense completion (HellaSwag $-15.7$ pp, WinoGrande $-9.2$ pp) suffer steep drops.

\paragraph{Three-way confounding and parameter-matched ablation builders.}
Because converting Qwen3.5-4B into EdgeRock-4B simultaneously (i) replaces full attention with $\mathrm{SWA}_{1024}\parallel\mathrm{RMA}$, (ii) adds $372{,}310{,}272$ RMA parameters, and (iii) applies four-stage post-training with always-on \texttt{<think>} formatting, neither the $+16.8$ pp MBPP gain nor the $-14.1$ pp LiveCodeBench drop can be attributed to RMA alone without matched controls. We supply structural ablation builders for full attention, SWA alone, SWA with a nominally parameter-matched sidecar, and the complete model. The controlled training runs remain open (Appendix~\ref{app:theory-training}).

\begin{table}[!htbp]
\centering\footnotesize
\setlength{\tabcolsep}{5pt}
\caption{Descriptive grouping of 29 published tasks~\cite{ji2026edgerock}. We subtract displayed one-decimal scores before averaging, with one vote per task. The first group includes DROP (F1, $+1.2$ pp). The English group sums to $+0.1$ pp over seven tasks.}
\label{tab:domain-summary}
\begin{tabularx}{\linewidth}{@{}Yrrrl@{}}
\toprule
Domain family (count) & Gains / Drops & Mean $\Delta$ (pp) & Range (pp) & Representative shifts\\
\midrule
Canonical code \& instructions (5) & 4 / 1 & $+6.4$ & $-1.6$ to $+16.8$ & MBPP $+16.8$, HumanEval $+10.7$, IFBench $+5.0$\\
English knowledge \& science (7) & 4 / 3 & $0.0$ & $-12.7$ to $+7.2$ &
SuperGPQA $+7.2$, MMLU $+3.0$, GPQA $-12.7$\\
Core \& competition math (8) & 0 / 8 & $-3.0$ & $-8.5$ to $-0.3$ &
AIME mean $-3.2$, HMMT Nov $-8.5$\\
Hard reasoning \& contest code (4) & 0 / 4 & $-6.3$ & $-14.1$ to $-0.8$ & LiveCodeBench v6 $-14.1$, BBEH $-5.7$, MuSR $-4.5$\\
Chinese, logic \& completion (5) & 0 / 5 & $-11.0$ & $-15.7$ to $-9.2$ & HellaSwag $-15.7$, CMMLU $-10.6$, LogiQA2 $-10.0$\\
\midrule
\textbf{All 29 text benchmarks} & \textbf{8 / 21} & \textbf{$-2.5$} & \textbf{$-15.7$ to $+16.8$} & \textbf{Mean 77.2\% vs.\ 79.7\% (Qwen3.5-4B)}\\
\bottomrule
\end{tabularx}
\end{table}

\subsection{Cluster Resampling and Variable-Binding Probes}
\label{sec:causal-diagnostics}

\paragraph{Cluster-level bootstrap confidence intervals.}
Repeated attempts within a prompt can share difficulty. Our evaluation tools support resampling whole clusters and, for fully matched records, paired resampling~\cite{cluster_bootstrap}. Appendix~\ref{app:diagnostics-stats} gives the actual identifiers and weighting rules. The published aggregate scores alone do not support prompt-level significance tests.

\paragraph{Why naive slot inspection fails on the $53.1\%$ variable-binding bottleneck.}
Ji et al.~\cite{ji2026edgerock} evaluated 256 contexts of $16\mathrm{K}$ to $130{,}000$ input tokens. Zeroing all eight RMA outputs in the adapted EdgeRock-4B reduced query accuracy from $964/1{,}024$ ($94.1\%$) to $4/1{,}024$ ($0.4\%$) and complete-context success from $205/256$ to $0/256$. This intervention measures dependence after adaptation. It cannot predict how a separately trained model without RMA would perform.
With RMA enabled, variable binding accounts for $30/51$ failed
contexts ($34/64$ complete successes). Across the diagnostic suite,
both answers were correct in $230/256$ pairs requiring a change
and $247/256$ pairs requiring stability~\cite{ji2026edgerock}.
These pair-level outcomes do not identify retrieval accuracy within
the variable-binding subset. Inspecting end-of-generation \texttt{state.positions} or raw attention weights cannot causally attribute these errors for four reasons: (i) \emph{temporal mismatch} between query time $t_1$ and EOS time $t_2$; (ii) \emph{distributed contextual encoding} where $y\gets x$ is stored at a downstream token, another group, or GDN state; (iii) \emph{attention--causality decoupling} where high weight carries degraded values or hits a closed gate ($g_{t,h}\approx 0$); and (iv) \emph{compositional failure} downstream of accurate retrieval.

We combine query-time lifecycle records with four interventions and a baseline. The diagnostic returns one of five failure signatures, a correct prediction, or insufficient evidence (Appendix~\ref{app:diagnostics-stats}). Fault injection on small models tests the decision rules. We have not classified the 64 published binding contexts. A seven-track synthetic stress suite separately probes retention, conflict resolution, robustness, and abstention.

%% file: audit_sections/05_serving_protocols.tex
\section{Hybrid-State Serving Protocols: Prefix Snapshots and Transactional Speculation}
\label{sec:serving}

Prefix reuse and speculative decoding~\cite{pagedattention,sglang,speculative_leviathan,speculative_chen} require a well-defined continuation state. In EdgeRock, recurrent updates, sliding-window overwrites and block commits can discard information. A shorter token count alone cannot recover the earlier state. We study native single-request serving with the baseline state in Equation~\ref{eq:history-state}.

\subsection{Full-Hybrid Prefix Snapshot Caching and the Dense-Snapshot Trap}
\label{sec:prefix-cache}

Resuming an EdgeRock prefix of length $t$ requires jointly restoring all 24 GDN recurrent and convolution states, all eight chronologically unrolled SWA rings (resolving heterogeneous physical ring phases), all eight RMA committed banks and metadata, and final-token logits (avoiding re-consuming token $t-1$). To prevent silent cross-model or cross-mask aliasing, our \texttt{PrefixCacheKey} computes a SHA-256 digest over the \emph{entire} prefix token tuple (never only a trailing window), attention mask, positional encoding mode (\texttt{1d\_text} vs.\ \texttt{4d\_mrope}), layer capacity signature, precision contract, and tracked model parameter versions, while binding independent cache namespaces per model instance.

\paragraph{Boundary pending elision and storage economics.}
At a commit boundary, omitting pending KV saves exactly
$8\,\mathrm{MiB}$ per sequence, with additional savings from
omitted pending scores. The resulting history-only estimate is
about $89.76\,\mathrm{MiB}$ before other adjustments. Across
512 boundaries it gives roughly $45\,\mathrm{GiB}$. Actual snapshot
storage also depends on logits, positions and metadata. We therefore use endpoint or sparse snapshots under an LRU byte budget. Continuation tests compare a restored snapshot against a cold prefix around commit boundaries.

\subsection{Transactional Speculative Decoding Across Commit Boundaries}
\label{sec:speculative}

Because verifying $K_{\mathrm{draft}}$ draft tokens can trigger mid-draft top-$K$ evictions in $\mathcal M_{b,g}$ alongside GDN and SWA ring overwrites, decrementing token counters cannot roll back rejected suffixes. Our \texttt{TransactionalSpeculativeDecoder} enforces exact transactional semantics (Algorithm~\ref{alg:speculative-decode}, Appendix~\ref{app:serving-ledger}):
\begin{enumerate}
\item Capture a confirmed full-hybrid snapshot $\mathcal S_t$ (omitting pending buffers whenever $t\equiv 0\pmod C$).
\item Restore $\mathcal S_t$ into an isolated verification cache $\mathcal H_{\mathrm{ver}}$ and evaluate $K_{\mathrm{draft}}$ draft tokens causally—honoring mid-draft block commits whenever $t+i\equiv 0\pmod C$.
\item Apply exact greedy matching or unbiased residual rejection sampling~\cite{speculative_leviathan,speculative_chen}, accepting with probability $\min(1, p_i(\hat y_i)/q_i(\hat y_i))$ and sampling corrections from $\mathrm{Normalize}(\max(0, p_i-q_i))$, while advancing the PRNG monotonically (never rolling back RNG state, which would bias acceptance).
\item Adopt the verified cache on full acceptance without truncation, consuming a bonus token if emitted. Otherwise restore the snapshot and replay the consumed prefix, including a nonterminal correction. The final EOS or stop-triggering token is emitted without advancing the cache. Numerical equivalence depends on backend and precision.
\end{enumerate}

\paragraph{Observed decode cost.}
Let $D_s,D_o$ denote decode wall times, $N_s,N_o>0$ emitted
token counts, and $S>0$ speculative steps. Our timer includes
drafting, verification, snapshot handling, acceptance, state
commit or replay, and residual overhead. The comparison
\begin{equation}
 D_s/S < (N_s/S)(D_o/N_o)
 \quad\Longleftrightarrow\quad D_s/N_s < D_o/N_o
 \label{eq:speculative-speedup}
\end{equation}
compares amortized decode cost. End-to-end latency also includes
prefill and setup. The implementation reports a generation-time
win only for equal positive output lengths.
We use a prompt-lookup proposer and the optional \texttt{--speculative-measure-baseline} timer. The recorded comparison uses all emitted tokens, unlike the throughput convention that excludes the first output per request.

%% file: audit_sections/06_h100_evaluation.tex
\section{Independent Hopper H100 SXM Systems and Serving Evaluation}
\label{sec:h100}

Ji et al.~\cite{ji2026edgerock} report a historical Hopper comparison ($12{,}124$ versus $1{,}889$ output tokens/s at $32\mathrm{K}+32\mathrm{K}$ with different batch sizes, 512 and 64). Their H800 qualification reports $210.726$ and $8{,}217.190$ output tokens/s at $B=1$ and $512$ on $4\mathrm{K}+2\mathrm{K}$. We analyze our archived single-H100 measurements from 2 December 2026. Appendix~\ref{app:h100-receipts} gives software versions and timing conventions. This revision adds CPU experiments only.

\subsection{Independent Prompts, Throughput, and Memory Allocation}
\label{sec:h100-qual}

\begin{figure}[!tbp]
\centering
\includegraphics[width=\linewidth]{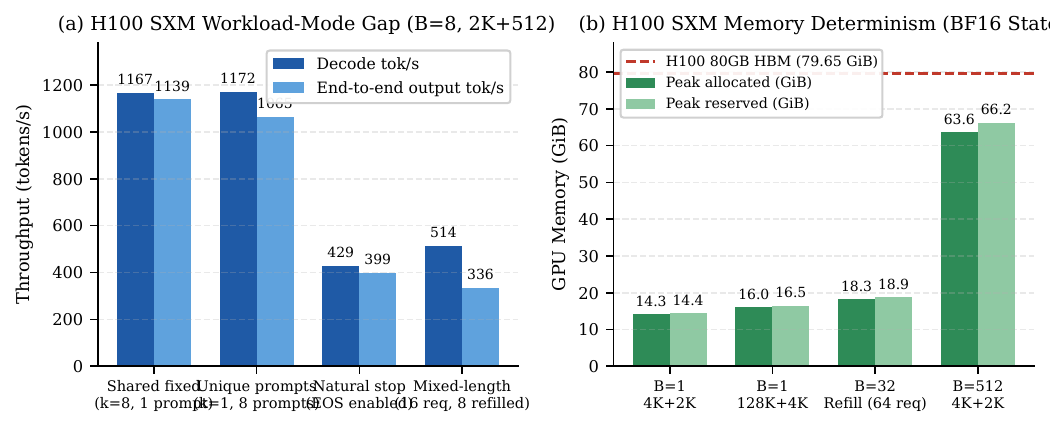}
\caption{\textbf{Independent H100 SXM systems evaluation.} \textbf{(a)} Throughput drop from shared-prompt fixed-length runs (\texttt{fixed\_shared}) to unique prompts, EOS-enabled \texttt{natural\_stop}, and \texttt{mixed\_length} refill waves ($B=8$, $2\mathrm{K}+512$). \textbf{(b)} Peak allocated and reserved GPU memory across $B=1$ ($4\mathrm{K}$ and $128\mathrm{K}$ prefill), $B=32$ refill, and $B=512$ ($63.58\,\mathrm{GiB}$ alloc / $66.23\,\mathrm{GiB}$ res within 80GB HBM).}
\label{fig:h100-workloads}
\end{figure}

Table~\ref{tab:h100-main} and Figure~\ref{fig:h100-workloads}b summarize our independent H100 SXM qualification under the released \texttt{bf16\_non\_anchor} + deterministic grouped \texttt{EFFICIENT\_ATTENTION} physical-ring runtime (\texttt{fast} profile, independent prompts \texttt{k=1}):
\begin{itemize}
\item \textbf{Throughput and separate digest checks for $B=1$ and $B=512$ runs:} Across three fresh processes on $4\mathrm{K}+2\mathrm{K}$, $B=1$ achieves median \textbf{205.040 output tok/s} (trials $201.871 / 205.864 / 205.040$; median decode $207.411\,\mathrm{tok/s}$) at $14.270\,\mathrm{GiB}$ allocated ($14.438\,\mathrm{GiB}$ reserved), and $B=512$ achieves median \textbf{8,026.025 output tok/s} (trials $8029.830 / 8022.867 / 8026.025$; $12{,}218.44\,\mathrm{tok/s}$ decode on median run) at $63.578\,\mathrm{GiB}$ allocated ($66.230\,\mathrm{GiB}$ reserved) with $5{,}317{,}853{,}184\,\mathrm{B}$ ($4.95\,\mathrm{GiB}$) shared packed BF16 weights ($216$ bitwise checks). Independent 2-process runs produce identical output token SHA-256 digests at both $B=1$ ($4\mathrm{K}+512$) and $B=512$ ($1024+256$, $131{,}072$ output tokens).
\item \textbf{Peak allocation at $128\mathrm{K}$ prefill and $B=32$ dynamic refill:} A $B=1$, $128\mathrm{K}+4\mathrm{K}$ run peaks at \textbf{16.000\,GiB} allocated ($16.529\,\mathrm{GiB}$ reserved)—only $+1.73\,\mathrm{GiB}$ above $4\mathrm{K}$ prefill—sustaining $208.540$ decode tok/s ($\mathrm{TTFT}=2.997\,\mathrm{s}$, $180.970$ output tok/s). Dynamic slot refill at $B=32$ ($64$ logical requests, $32$ refilled) sustains $1{,}548.28$ decode tok/s at $18.314\,\mathrm{GiB}$ allocated ($18.889\,\mathrm{GiB}$ reserved).
\end{itemize}

\begin{table}[!htbp]
\centering\footnotesize
\setlength{\tabcolsep}{4.5pt}
\caption{Archived H100 SXM measurements on the native fast profile. Output rates are medians of three processes for the two
$4\mathrm{K}+2\mathrm{K}$ rows. At $B=512$, the median-output run
decoded at $12{,}218.44$ tokens/s, while the median decode rate was
$12{,}216.63$ tokens/s. Separate output-digest comparisons used
$4096+512$ at $B=1$ and $1024+256$ at $B=512$.
Appendix~\ref{app:h100-receipts} gives abbreviated digests.}
\label{tab:h100-main}
\begin{tabularx}{\linewidth}{@{}lrrrrY@{}}
\toprule
Experiment / Workload & Output TPS & Decode TPS & Alloc.\ (GiB) & Res.\ (GiB) & Key verification finding\\
\midrule
$B=1$, 4K+2K (3 procs, \texttt{k=1}) & 205.040 & 207.411 & 14.270 & 14.438 & Separate $4096+512$ digest check\\
$B=512$, 4K+2K (3 procs, \texttt{k=1}) & 8,026.025 & 12,218.44 & 63.578 & 66.230 & $4.95\,\mathrm{GiB}$ shared weights (216 checks); separate digest check\\
$B=1$, 128K+4K (1 run, \texttt{k=1}) & 180.970 & 208.540 & 16.000 & 16.529 & $\mathrm{TTFT}=2.997\,\mathrm{s}$; one measured peak\\
$B=32$ refill (64 req, 512 cap) & 1,098.30 & 1,548.28 & 18.314 & 18.889 & $32$ refilled attempts, $64$ committed groups\\
\midrule
\texttt{fixed\_shared} ($B=8$, \texttt{k=8}) & 1,139.00 & 1,167.00 & 14.40 & 14.59 & 1 prompt (2,048 prefill), 4,096 gen, 0 refilled\\
\texttt{unique\_prompts} ($B=8$, \texttt{k=1}) & 1,065.05 & 1,171.77 & 16.68 & 16.96 & 8 prompts (16,384 prefill), 4,096 gen, 0 refilled\\
\texttt{natural\_stop} ($B=8$, \texttt{k=1}) & 399.25 & 429.14 & 16.68 & 16.96 & 8 prompts, 1,941 gen, EOS enabled (tail underfill)\\
\texttt{mixed\_length} ($B=8$, \texttt{k=1}) & 335.97 & 514.24 & 16.68 & 16.96 & 16 prompts (20,474 prefill), 3,576 gen, 8 refilled\\
\bottomrule
\end{tabularx}
\end{table}

\subsection{Throughput under Four Synthetic Workloads}
\label{sec:h100-workloads}

At $B=8$, the fixed shared-prompt and mixed-length workloads
yielded $1{,}139.00$ and $335.97$ output tokens/s, respectively
($3.39\times$). Several workload factors changed together.
 The intermediate unique-prompt and natural-stop runs yielded $1{,}065.05$ and $399.25$ output tokens/s. In particular, changing the number of prompts, stopping rule, and refill schedule together prevents attribution to a single bottleneck.

\subsection{Prefix Snapshots, Transactional Speculation, and Evaluation Pipelines}
\label{sec:h100-serving}

\begin{figure}[!tbp]
\centering
\includegraphics[width=\linewidth]{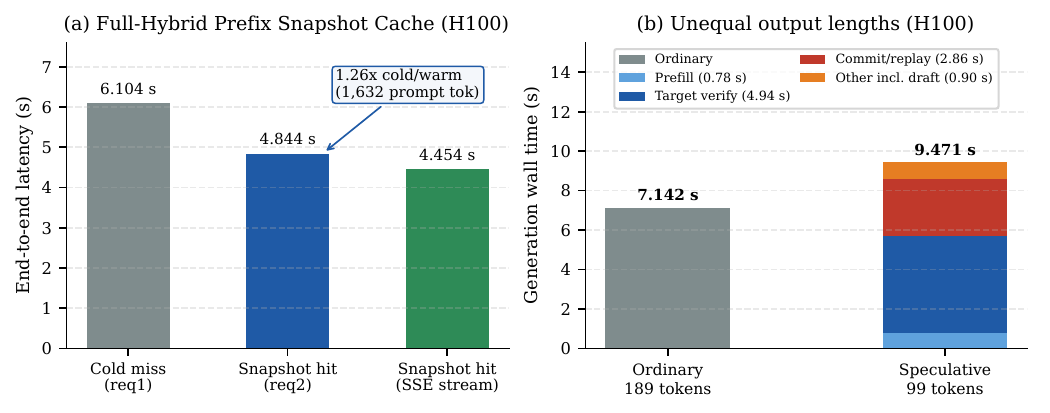}
\caption{Archived single-request H100 measurements. (a) One cold and one warm HTTP request, followed by a separate SSE observation. (b) Generation times include prefill. The two output lengths differ, so the bars do not estimate matched-length acceleration.}
\label{fig:h100-serving}
\end{figure}

\begin{itemize}
\item \textbf{Prefix snapshots.} The growing four-turn API example recorded three hits after the initial miss. In one ordered HTTP comparison with 1,632 prompt and 145 completion
tokens per request, the cold and warm times were $6.1043$ and
$4.8438$ s ($1.26\times$). The separate SSE observation was
$4.4543$ s. No production-traffic estimate or paired SSE speedup
is inferred.
\item \textbf{Transactional speculation.} Generation took
$9.471$ s for 99 tokens with speculation and $7.142$ s for
189 tokens with ordinary decoding. Including prefill, these
observations correspond to $95.67$ and $37.79$ ms per emitted token.
Decode-only costs were $87.81$ and $37.40$ ms per emitted token.
Of 201 proposals, 94 were evaluated and 32 accepted
($34.04\%$ of evaluated tokens, $15.92\%$ of proposals).
Verification took $4.938$ s and state commit/replay $2.855$ s.
Over 67 steps, the two sides of Eq.~\ref{eq:speculative-speedup}
were $129.75$ and $55.27$ ms per step. Unequal lengths leave
\texttt{net\_speedup\_achieved} unset, so this run establishes
no matched-length latency ratio.
\item \textbf{Pipeline checks.} The stress, text, memory and vision pipelines completed
$16/16$, $12/12$, $2/2$ and $4/4$ scheduled cases, respectively.
These are completion counts. For example, memory exact match
was $0.75$. The stress suite uses textual patch descriptors.
The smoke tests exercise execution and scoring only.
\end{itemize}

\subsection{External Continuous-Batching Audit: vLLM and SGLang on H100 SXM}
\label{sec:h100-external}

Testing external serving adapters on H100 SXM (\texttt{PyTorch 2.13.0+cu130}) uncovered critical engine-level boundaries (Table~\ref{tab:external-audit}):
\begin{enumerate}
\item \textbf{vLLM graph divergence.} Greedy outputs diverged in the archived vLLM 0.28.0 and 0.29.0 graph tests. Under the tested graph configuration, the reported divergence
persisted with the upstream Qwen model after removal of EdgeRock
modules. This narrows the failure to a path that does not require
RMA. The responsible operation remains unresolved. Eager-mode
and SGLang parity refer to the tested versions, inputs and batch sizes. In the standalone memory test, the maximum absolute deviation from eager execution was zero.
\item \textbf{SGLang 0.5.20.} With decode graph batches 1, 2 and 4, the FA3 backend and DeepGEMM JIT disabled, the tested greedy outputs agreed with the native reference for a single request, a padded batch, and eight requests in two waves.
\end{enumerate}

\begin{table}[!htbp]
\centering\footnotesize
\setlength{\tabcolsep}{4.5pt}
\caption{Our H100 SXM external serving adapter audit (\texttt{PyTorch 2.13.0+cu130}; TP=1, FP32 GDN state $\approx 121.76\,\mathrm{MiB}$/seq).}
\label{tab:external-audit}
\begin{tabularx}{\linewidth}{@{}lllY@{}}
\toprule
Engine (version) & Execution mode & Parity \& concurrency & Verified H100 SXM boundary\\
\midrule
PyPI \texttt{vllm} (\texttt{0.28.0 / 0.29.0}) & \texttt{FULL\_DECODE\_ONLY} & Step-1 divergence & Reproduced on pure upstream \texttt{Qwen3\_5ForCausalLM} without RMA\\
Standalone \texttt{EdgeRockMemory} & SM90 CUDA Graph & \textbf{0.0 max diff} & \texttt{PAD\_SLOT\_ID=-1} verified; \texttt{slot\_totals = [0, 301, 301, 301, 0]}\\
PyPI \texttt{vllm} (\texttt{0.29.0}) & \texttt{--enforce-eager} & \textbf{100\% greedy parity} & $B=1$, $B=3$ concurrent, $8$-way slot reuse ($1{,}600$ tok/req) pass\\
\texttt{sglang} (\texttt{0.5.20}) & Decode graphs (\texttt{1 2 4}, \texttt{fa3}) & \textbf{100\% greedy parity} & Used \texttt{SGLANG\_ENABLE\_JIT\_DEEPGEMM=0} on CUDA~12.8; $B=1/3/8$ pass\\
\bottomrule
\end{tabularx}
\end{table}

%% file: audit_sections/07_related_discussion_conclusion.tex
\section{Related Work, Limitations, and Conclusion}
\label{sec:discussion}

\subsection{Related Work}
\label{sec:related}

\paragraph{Linear-time backbones and bounded-memory hybrids.}
Recurrent models~\cite{mamba,rwkv7,xlstm,xlstm7b} can struggle with copying~\cite{repeatafterme}. Hybrids use local windows~\cite{recurrentgemma,samba} or periodic global attention~\cite{qwen35,kimilinear}. Other approaches compress KV~\cite{deepseekv2,kivi}, sparsify reads~\cite{deepseekv32,deepseekv4}, or learn which entries to keep~\cite{anllm,hola,ahn,lte}. Alongside training-free eviction~\cite{streamingllm,h2o,snapkv}, these motivate our study of admission and read normalization in EdgeRock-4B~\cite{ji2026edgerock}.

\paragraph{Reproducibility audits and hybrid serving systems.}
Paged caches~\cite{pagedattention}, prefix reuse~\cite{sglang}, attention kernels~\cite{flashattention3,flashattention4,flashinfer} and speculative decoding~\cite{speculative_leviathan,speculative_chen} address different costs. EdgeRock also requires recovery of recurrent state and pending writes.

\subsection{Limitations of Our Study}
\label{sec:limitations}

\begin{enumerate}
\item \textbf{Training scope.} The paired experiment measures recognition of designated anchor tokens in short synthetic sequences. Neither the sidecar controls nor the four extension families have undergone matched full-scale 4B retraining in this study.
\item \textbf{Aggregate evidence.} We use the published final-checkpoint task table. Its rounded scores cannot recover prompt-level covariance or isolate the effects of architectural changes.
\item \textbf{Diagnostic scope.} Injected faults exercise the classifier. We do not estimate mechanism frequencies on the original 64 binding contexts. The patch competition test uses textual descriptors.
\item \textbf{Serving scope.} The snapshot and speculation trials cover single requests on one H100. Multi-tenant state management and continuous batching remain untested.
\end{enumerate}

\subsection{Reproducibility Statement}
\label{sec:reproducibility}

The upstream model and reported evaluation scores are from Ji et al.~\cite{ji2026edgerock}. Our audit baseline is \texttt{Jacky628/EdgeRock} at \texttt{ed86d9535707}. We use the archived measurement files under \texttt{docs/paper/receipts/} for H100 results. No GPU measurements were repeated for this revision. The local revision includes \texttt{revision/run\_paired\_scorer.py}, paired traces, the benchmark mapping, and a read-only arithmetic check. The figure script reads the saved records without retraining.

All eight files listed in \texttt{runtime/optimizations/SOURCE.json} match the manifest's release hashes. Six also match the historical report-source hashes. The two references differ for the selected and fusion modules. The separate \texttt{inference\_kernels.py} file differs from upstream \texttt{ef10366bc38d}.

\subsection{Conclusion}
\label{sec:conclusion}

Fixed-capacity history makes memory use predictable at the level of persistent tensors. It also gives individual admission decisions long-lived consequences. In our paired experiment an explicit ranking signal learned a synthetic cue that the hard selection path alone could not directly supervise. A useful next test would couple matched training with query-time interventions on the same binding examples. For serving, the measured cost of preserving state must be included alongside verification, and latency claims require comparable outputs.

%% file: audit_sections/references.tex
\clearpage
\phantomsection
\addcontentsline{toc}{section}{References}
\begingroup
\small
\urlstyle{same}
\setlength{\parskip}{0pt}

\endgroup

%% file: audit_sections/appendix_a_theory_and_training.tex
\FloatBarrier
\section{Training Supervision, Parameter-Matched Sidecars, and RMA Extension Equations}
\label{app:theory-training}

\subsection{Offline Post-Hoc Utility Proxies and Reference Four-Stage Curriculum}

In \texttt{runtime/training/losses.py}, for $H_b>0$ we use
\[
 \mathcal Q_k=\{q<T:\ b(q)>b(k),\quad W_l\le q-k<W_l+H_b C,
 \quad \mathrm{labels}[q]\ne-100\}.
\]
The label condition applies when labels are supplied. In the three
attention proxies, weights are normalized over the preceding candidate
slice and a null slot before distance and label masking. They need
not equal attention on the retained bank. The KL proxy excludes a
source--group record from reads and converts projected logits to
FP64 for log-softmax and KL accumulation.
The utility mask uses the label at position $q$, whereas the
next-token loss at $q$ uses the label at $q+1$. These conventions
can select different positions at response boundaries. We therefore
describe the former as a position mask and do not assume exact
alignment with the next-token loss. The sums below run over $\mathcal Q_k$. We write $w_{q,k,g,h}$ for the slice-normalized proxy weight, $g_{q,h}$ for the signed gate, and $\mathcal H_g$ for heads in group $g$.
\begin{enumerate}
\item \textbf{Gate-weighted attention mass (\texttt{attention\_mass}):}
\begin{equation}
y_{k,g} = \sum_{q\in\mathcal Q_k}\frac{1}{|\mathcal H_g|}\sum_{h\in\mathcal H_g} |g_{q,h}|\,w_{q,k,g,h}.
\label{eq:proxy-mass}
\end{equation}
\item \textbf{Value-norm-weighted attention (\texttt{value\_norm\_weighted\_attention}):}
\begin{equation}
y_{k,g} = \sum_{q\in\mathcal Q_k}\|v_{k,g}\|_2\,\max_{h\in\mathcal H_g}\bigl(|g_{q,h}|\,w_{q,k,g,h}\bigr).
\label{eq:proxy-vnorm}
\end{equation}
\item \textbf{Closed-form leave-one-out read-vector sensitivity (\texttt{read\_vector\_sensitivity}):}
For a fixed attention distribution and $w_k<1$, removing one entry gives $r_{-k}=(r-w_kv_k)/(1-w_k)$ if all other logits remain fixed, including the null logit. Thus the exact change is $w_k\|v_k-r\|_2/(1-w_k)$. The implemented proxy below clips the denominator and need not equal a rerun with an occupancy-dependent null logit.
\begin{equation}
y_{k,g} = \sum_{q\in\mathcal Q_k}\max_{h\in\mathcal H_g}\!\left(|g_{q,h}|\,\frac{w_{q,k,g,h}}{\max(1-w_{q,k,g,h},10^{-4})}\|v_{k,g}-r_{q,h}\|_2\right).
\label{eq:proxy-loo}
\end{equation}
\item \textbf{Counterfactual FP64 output KL (\texttt{counterfactual\_kl}):}
For short sequences we exclude the selected source--group record from a layer's read softmax and compute $\sum_{q\in\mathcal Q_k}\mathrm{KL}(p_\theta(\cdot\mid x_{\le q})\|p_\theta^{(-(k,g))}(\cdot\mid x_{\le q}))$. The model forward and vocabulary projection retain their original precision.
\end{enumerate}

Table~\ref{tab:stage-recipes} documents our reference four-stage conversion curriculum (\texttt{runtime/training/stages.py}), implementing the stage progression sketched by Ji et al.~\cite{ji2026edgerock} with explicit scorer ranking weights $\lambda_{\mathrm{rank}}$. In stage $\mathrm{RLVR}$, the standard next-token loss $\mathcal L_{\mathrm{LM}}$ in Equation~\ref{eq:joint-loss} is replaced by a group-normalized policy gradient objective $\mathcal L_{\mathrm{PG}}=-\mathbb E[\hat A\,\bar\ell_{\mathrm{resp}}]$ with $\hat A=(R-\mu_R)/(\sigma_R+10^{-6})$ while retaining $\lambda_{\mathrm{rank}}\mathcal L_{\mathrm{rank}}$.

\begin{table}[!htbp]
\centering\footnotesize
\setlength{\tabcolsep}{4.5pt}
\caption{Reference four-stage conversion curriculum implemented in our training pipeline (\texttt{runtime/training/stages.py}).}
\label{tab:stage-recipes}
\begin{tabularx}{\linewidth}{@{}llrrllY@{}}
\toprule
Stage & Backbone & Max len & $\lambda_{\mathrm{rank}}$ & Default LR & Utility proxy & Primary training objective\\
\midrule
$\mathrm{M0}$ & Frozen & 16,384 & $0.25$ & $2\times 10^{-4}$ & \texttt{attention\_mass} & Warm up $372.31\mathrm{M}$ RMA writer, scorer, projections, and gates\\
$\mathrm{R}$ & Unfrozen & 65,536 & $0.10$ & $5\times 10^{-5}$ & \texttt{attention\_mass} & Joint long-context adaptation of GDN, SWA, MLP, and RMA\\
$\mathrm{S}$ & Unfrozen & 32,768 & $0.10$ & $2\times 10^{-5}$ & \texttt{read\_vector\_sens.} & Supervised \texttt{<think>} reasoning and multimodal alignment\\
$\mathrm{RLVR}$ & Unfrozen & 32,768 & $0.05$ & $1\times 10^{-6}$ & \texttt{attention\_mass} & Group-normalized policy optimization + ranking regularization\\
\bottomrule
\end{tabularx}
\end{table}

\subsection{Exact Integer Parameter-Matched Sidecar Construction}

Our sidecar \texttt{ParameterMatchedSidecarMLP} (\texttt{runtime/training/ablations.py}) represents the $+372{,}310{,}272$ RMA parameter budget ($P_l=46{,}538{,}784$ per layer across all eight layers in $\mathcal L_{\mathrm{RMA}}$) in a control without persistent retrieval by attaching a zero-KV parallel branch at each $l\in\mathcal L_{\mathrm{RMA}}$ consisting of:
\begin{itemize}
\item an RMSNorm of size $D=2{,}560$,
\item a bias-free SwiGLU branch with hidden width $D_{\mathrm{side}}=\lfloor (P_l-D)/(3D)\rfloor=6{,}059$ ($3DD_{\mathrm{side}}=46{,}533{,}120$ parameters, down-projection zero-initialized so the layer matches the pretrained SWA residual at step~0), and
\item an inert zero-multiplied residual vector of length $r_l=(P_l-D)\bmod(3D)=3{,}104$ so that $D+3DD_{\mathrm{side}}+r_l = 46{,}538{,}784 = P_l$ exactly per layer ($372{,}310{,}272$ across all 8 layers).
\end{itemize}
The \texttt{gdn\_swa\_param\_matched} sidecar matches the nominal
parameter count of \texttt{edgerock\_full}. Its $24{,}832$ inert
parameters contribute no functional capacity. Neither
\texttt{source\_full\_attention} nor \texttt{gdn\_swa\_no\_rma}
is constrained to this count. The builders do not establish
equal compute, optimization dynamics, or downstream performance.

\subsection{Mathematical Specifications of the Four Backward-Compatible RMA Extensions}

The extensions are optional and disabled by default. The nine core memory fields are unchanged. Extensions with additional state require that state to be carried across resumptions.

\paragraph{1. Capacity-aware null logit in PyTorch and 4-split Hopper Triton Flash-decoding.}
For group $g$'s valid anchor occupancy $n_g=\sum_{j=1}^{K}\mathbb I[\mathrm{pos}_{g,j}\ge 0]$, we replace $\ell_0=0$ with
\begin{equation}
 \ell_{0,h}(n)=
 \begin{cases}0,&n=0,\\ \log n+b_h^{\rm null},&n>0.\end{cases}
 \label{eq:cap-null}
\end{equation}
For $n=0$ the null mass is one. For $n>0$, writing
$A_n=n^{-1}\sum_i e^{\ell_i}$ gives
$\alpha_0=(1+n A_n)^{-1}$ for a fixed zero null logit and
$\alpha_0=\sigma(b_h^{\rm null}-\log A_n)$ for the adjusted logit.
The fixed-null value $1/1025$ assumes $n=1024$ and $A_n=1$.
Opposing value components may cancel, and the gate may suppress the read. The bias is initialized to zero. In the four-split decode reduction, $m_s$ and $d_s$ are the attention maximum and shifted exponential sum for split $s$. We compute
\begin{equation}
m^* = \max\!\bigl(\ell_{0,h}(n_g),\,\max_s m_s\bigr),\qquad
\mathrm{den} = e^{\ell_{0,h}(n_g)-m^*} + \sum_{s=0}^{3} d_s e^{m_s-m^*},
\label{eq:triton-reduce}
\end{equation}
and rescale the weighted value accumulator by $\mathrm{den}^{-1}$. On H100 SXM, Triton-vs-Torch BF16 maximum absolute differences are $0.0156$ (indexed prefill) and $0.0312$ (4-split decode).

\paragraph{2. Quota, age-bias, causal EMA read-feedback, and block-end admission.}
We implement four opt-in admission controls to counteract Proposition~\ref{prop:threshold-monotonicity} distractor lock-in:
\begin{itemize}
\item \emph{Associative static quota ($K=K_{\mathrm{long}}+K_{\mathrm{recent}}$):} Assigns the $K_{\mathrm{recent}}$ largest deduplicated source positions priority $10^{30}+t_i$ and fills the remaining $K_{\mathrm{long}}$ slots by descending $a_i$ with bidirectional backfill whenever one partition is underfilled.
\item \emph{Prefix-scan-invariant linear age bias:} Evaluates $\tilde a_i=a_i+\lambda_{\mathrm{age}} t_i$; because the current step $t$ cancels in pairwise comparisons $(a_i-\lambda_{\mathrm{age}}(t-t_i))-(a_j-\lambda_{\mathrm{age}}(t-t_j))=\tilde a_i-\tilde a_j$, associativity (Proposition~\ref{prop:topk-invariant}) is preserved.
\item \emph{Causal EMA read-feedback rescoring:} Tracks group-averaged non-null attention utilization $f_j\gets \rho f_j+(1-\rho)\bar w_j$ in auxiliary state outside the 9 dataclass fields and rescores surviving anchors at block commit $b+1$ via $\tilde a_j^{(b+1)}=a_j^{\mathrm{base}}+\alpha_{\mathrm{fb}}f_j-\beta_{\mathrm{fb}}\frac{(b+1)C-t_j}{C}$.
\item \emph{Block-end contextualized admission:} Computes a mean-pooled summary vector strictly over the completed block $\mathcal B_b$ before scoring candidates in $\mathcal B_b$, preventing any cross-block leakage while enriching local salience context.
\end{itemize}

\paragraph{3. Iso-$72\,\mathrm{MiB}$ heterogeneous layer schedules.}
With per-layer lists $(W_l,K_l)$ satisfying $\sum_{l\in\mathcal L_{\mathrm{RMA}}} W_l=\sum_{l\in\mathcal L_{\mathrm{RMA}}} K_l=8{,}192$, shifting $\Delta=512$ slots between early ($\{3,7,11,15\}$) and late ($\{19,23,27,31\}$) hybrid layers preserves the exact $72.00\,\mathrm{MiB}$ Tier-1 KV budget. For external vLLM and SGLang adapters whose page tables require uniform $W_l$, we enforce an explicit validation rule allowing heterogeneous $K_l$ while requiring uniform $W_l$.

\paragraph{4. Conditional unrotated rank-$256$ two-hop retrieval.}
When \texttt{two\_hop\_enabled} is active, after reading the first-hop vector $r_t^{(1)}$ from $\mathcal M_{b(t)}$, we refine the \emph{unrotated} query $\bar q_{t,h}$ before applying RoPE $R(\mathbf p_t)$:
\begin{equation}
\bar q_{t,h}^{(2)} = \operatorname{RMS}_{\gamma_{Q2}}\!\Bigl(\bar q_{t,h} + \eta_h\bigl[W_{\mathrm{up}}\,W_{\mathrm{down}}\operatorname{vec}(r_t^{(1)})\bigr]_h\Bigr),\qquad
q_{t,h}^{(2)} = R(\mathbf p_t)\bar q_{t,h}^{(2)},
\label{eq:two-hop}
\end{equation}
with $W_{\mathrm{down}}\in\mathbb R^{256\times 4096}$, $W_{\mathrm{up}}\in\mathbb R^{4096\times 256}$, and zero-initialized output scale $\gamma_h$ yielding $r_t=r_t^{(1)}+\gamma_h r_t^{(2)}$. Candidate writing and block admission occur strictly once per token (verified \texttt{total == 517} on H100 SXM).

%% file: audit_sections/appendix_b_diagnostics_and_stats.tex
\FloatBarrier
\section{Cluster Resampling, Intervention Signatures, and Stress Tests}
\label{app:diagnostics-stats}

\subsection{Cluster-Level and Synchronized Paired Cluster-Bootstrap Inference}

Repeated attempts can be correlated within a prompt. Under positive intracluster correlation, treating them as independent can understate uncertainty~\cite{cluster_bootstrap}.
The module \texttt{runtime/evaluation/statistics.py} provides
ordinary and paired cluster bootstrap intervals
(default $1{,}000$ draws, seed $20260923$).

The evaluator (\texttt{runtime/evaluate.py}) groups observations in \texttt{source\_interval} using
\texttt{source\_sample\_id} for text, \texttt{pair\_id} for memory,
\texttt{context\_id} for stress, and task-dependent identifiers
for vision. Clusters are sampled with replacement within each
specified stratum. We recompute the benchmark callback when supplied
and otherwise use the observation mean. The interval uses the
$2.5$th and $97.5$th percentiles. Paired resampling requires full
identity coverage and shares draws across systems. The 29 published
score differences are descriptive.
The paired routine reports the descriptive tail fraction
$\min\{1,2\min(\Pr_*(\Delta^*\le0),\Pr_*(\Delta^*\ge0))\}$.
We do not use it as a calibrated significance test.
When every stratum contains only one cluster, resampling cannot
estimate between-cluster uncertainty. Such intervals should be
marked non-estimable.

\subsection{Variable-binding intervention signatures}
\texttt{runtime/diagnostics/variable\_binding.py} implements
\texttt{run\_variable\_binding\_attribution}. We compare a baseline
with forced retention, forced retention with source KV zeroed,
suppression of RMA outputs across the selected layers throughout
the forward pass, and a refreshed input. The margin is the target
logit minus the distractor logit at the final input position.
A correct baseline prediction takes precedence. Otherwise we collect
candidate signatures for admission, gate closure, write insensitivity,
and routing. A unique candidate is returned only without the
downstream-insensitivity flag. With no candidates, a recorded baseline
read, an absolute ablation effect above $10^{-4}$, and a refresh gain
above $10^{-4}$ yield the utilization label. All remaining cases
return \texttt{insufficient\_evidence}. These seven possible outputs
are operational labels. Injected faults do not establish the mechanism
frequencies in the 64 published variable-binding contexts.

\paragraph{Candidate rules.}
Write $m_X$ for the target--distractor margin under baseline $B$, forced retention $F$, masked forced retention $M$, ablation $A$, or refresh $R$. Survival and read indicators aggregate by logical OR over tracked positions and layers. The recorder requires a tracked attention weight above $10^{-4}$ for a read. For the forced run, let $g$ be the largest absolute gate, $u$ the largest mean pre-gate vector norm over layers with open gates, $v$ the largest mean post-gate vector norm, and $z$ the layer-average null weight, all at the query. With $\epsilon=10^{-6}$, the downstream flag is $g>\epsilon$, $u>\epsilon$, $v\le\epsilon$. We collect all applicable signatures:
\begin{itemize}
\item Admission: no baseline survivor and $m_F-m_B>10^{-5}$.
\item Gate: $g\le\epsilon$.
\item Routing: forced survival and either no forced read or $z\ge 0.5$.
\item Write: $g>\epsilon$, a forced read, $z<0.5$, no downstream flag, $|m_F-m_M|\le10^{-5}$, and either $u\le\epsilon$ or $m_R-m_F>10^{-4}$.
\end{itemize}
The utilization condition uses $|m_B-m_A|$ and $m_R-m_B$. Forced retention can displace other records, masking changes attention normalization, and refresh changes the input. Accordingly these contrasts need not identify a unique cause.

\subsection{Deterministic Seven-Track Memory Stress Suite}

To distinguish \emph{operational execution length} (bounded-memory decoding up to $256\mathrm{K}$ tokens) from \emph{effective semantic memory capacity} under realistic admission pressure, our \texttt{stress-gen} CLI command (implemented in \texttt{runtime/evaluation/stress\_suite.py}) generates a deterministic, seed-reproducible seven-track evaluation suite scored by \texttt{run.py evaluate --suite stress} (Table~\ref{tab:stress-tracks}).

\begin{table}[!htbp]
\centering\footnotesize
\setlength{\tabcolsep}{4.5pt}
\caption{Our seven-track deterministic memory stress suite targeting failure modes implied by Propositions~\ref{prop:threshold-monotonicity}--\ref{prop:null-dilution}.}
\label{tab:stress-tracks}
\begin{tabularx}{\linewidth}{@{}lYY@{}}
\toprule
Stress track & Target failure mechanism & Scoring \& diagnostic metrics\\
\midrule
\texttt{multi\_fact\_density} & Capacity saturation as independent key--value facts scale toward $K=1{,}024$ & Exact-match recall vs.\ fact density\\
\texttt{state\_update\_conflict} & Overwritten variable states when stale bindings retain higher write-time $a_{t,g}$ & Exact match + explicit \texttt{stale\_value\_error} rate\\
\texttt{salient\_distractor\_flood} & Monotone threshold inflation ($\tau_{b,g}\uparrow$, Prop.~\ref{prop:threshold-monotonicity}) from high-salience bursts & Retention accuracy under distractor injection\\
\texttt{task\_switch\_revisit} & Cross-topic context eviction followed by late-turn return to earlier premises & Revisit exact-match recovery\\
\texttt{semantic\_paraphrase} & Non-lexical query-to-anchor routing beyond exact surface string matching & Paraphrase retrieval exact match\\
\texttt{unanswerable\_abstention} & Null-slot dilution (Prop.~\ref{prop:null-dilution}) under absent targets with paired answerable controls & Abstention accuracy, \texttt{hallucination\_rate}, paired control accuracy\\
\texttt{multimodal\_slot\_competition} & Textual patch descriptors competing with symbolic facts for shared RMA slots & Exact-match retention under textual patch-descriptor competition\\
\bottomrule
\end{tabularx}
\end{table}

%% file: audit_sections/appendix_c_serving_and_ledger.tex
\FloatBarrier
\section{Four-Tier Persistent State Ledger and Execution Algorithms}
\label{app:serving-ledger}

\subsection{Exact Per-Sequence Persistent State Ledger}

In EdgeRock-4B ($8$ RMA layers, $G=4$ KV groups, $d=256$, BF16 $=2\,\mathrm{B}$), one KV slot across keys and values occupies $2\times 4\times 256\times 2 = 4{,}096\,\mathrm{B}=4\,\mathrm{KiB}$ per layer ($32\,\mathrm{KiB}$ across all $8$ hybrid layers). Summing $W=1{,}024$ local slots ($32.00\,\mathrm{MiB}$), $K=1{,}024$ committed anchors ($32.00\,\mathrm{MiB}$), and $C=256$ pending candidates ($8.00\,\mathrm{MiB}$) produces the \textbf{Tier-1 configured attention-KV upper bound} of $75{,}497{,}472\,\mathrm{B}=72.00\,\mathrm{MiB}$. During active decode, the local SWA ring stores the $W-1=1{,}023$ preceding tokens while the forward pass supplies the current token, giving the \textbf{Tier-2 decode-step attention-KV payload} of $75{,}464{,}704\,\mathrm{B}=71.97\,\mathrm{MiB}$ ($75{,}472{,}888\,\mathrm{B}$ including the $8\times 1{,}023$-byte ring mask). Adding the 24 GDN recurrent/convolution states and RMA selection metadata yields \textbf{Tier-3 complete persistent history} of $102{,}506{,}680\,\mathrm{B}=97.76\,\mathrm{MiB}$ under 16-bit GDN storage (Table~\ref{tab:state-budget}), or $121.76\,\mathrm{MiB}$ under FP32 GDN storage (portable \texttt{torch}, \texttt{vllm\_edgerock}, \texttt{sglang\_models}). \textbf{Tier-4 device memory} adds unquantized BF16 weights ($\approx 8.91\,\mathrm{GiB}$), CUDA Graphs, and runtime workspaces.

\begin{table}[!htbp]
\centering\footnotesize
\setlength{\tabcolsep}{4.5pt}
\caption{Audited Tier-3 persistent history ledger per sequence in the released 16-bit recurrent-state CUDA runtime ($1\,\mathrm{MiB}=2^{20}\,\mathrm{B}$). The audited optimized CUDA configurations store GDN matrices in BF16 (\texttt{bf16\_non\_anchor}, $24.00\,\mathrm{MiB}$) with FP32 updates.}
\label{tab:state-budget}
\begin{tabularx}{\linewidth}{@{}Ylrrr@{}}
\toprule
Persistent state component & Storage dtype & Exact bytes & MiB / seq & Share\\
\midrule
\textbf{Decode-step attention KV (Tier 2)} &  & \textbf{75,464,704} & \textbf{71.97} & \textbf{73.6\%}\\
\quad Local SWA ring ($W-1=1{,}023$ preceding slots) & BF16 & 33,521,664 & 31.97 & 32.7\%\\
\quad \textbf{RMA banks (8 layers, $G=4, d=256$)} & BF16 & \textbf{41,943,040} & \textbf{40.00} & \textbf{40.9\%}\\
\qquad Committed anchors ($K=1{,}024$ / group) & BF16 & 33,554,432 & 32.00 & 32.7\%\\
\qquad Pending candidates ($C=256$ / group) & BF16 & 8,388,608 & 8.00 & 8.2\%\\
\addlinespace[3pt]
\textbf{GDN linear-attention state (24 layers)} &  & \textbf{26,738,688} & \textbf{25.50} & \textbf{26.1\%}\\
\quad Recurrent state matrices ($32\times 128\times 128$) & BF16 & 25,165,824 & 24.00 & 24.6\%\\
\quad Causal \texttt{conv1d} state ($8{,}192\times 4$) & BF16 & 1,572,864 & 1.50 & 1.5\%\\
\addlinespace[3pt]
\textbf{Selection \& ring metadata} (scores, positions, masks, counters) & FP32 / INT32 / INT64 & \textbf{303,288} & \textbf{0.29} & \textbf{0.3\%}\\
\midrule
\textbf{Total persistent history (Tier 3, 16-bit GDN)} &  & \textbf{102,506,680} & \textbf{97.76} & \textbf{100.0\%}\\
\bottomrule
\end{tabularx}
\end{table}

\subsection{Logical Continuation State Contract and Serving Algorithms}

Across native \texttt{FixedMemoryHybridDynamicCache}, \texttt{vllm\_edgerock}, and \texttt{sglang\_models}, each RMA layer tracks the nine-field \texttt{IndependentMemoryState} tuple (\texttt{keys}, \texttt{values}, \texttt{scores}, \texttt{positions}, \texttt{pending\_keys}, \texttt{pending\_values}, \texttt{pending\_scores}, \texttt{count}, \texttt{total}), summarized in Table~\ref{tab:streaming-state}. Partial RoPE rotates $64$ of $256$ head dimensions ($\theta=10^7$, unscaled frequencies, max configured position $262{,}144$) with interleaved $(11,11,10)$ sections for multimodal inputs and $(t,t,t)$ for text~\cite{ji2026edgerock}. Algorithms~\ref{alg:anchor-update} and~\ref{alg:speculative-decode} formalize causal per-token updates and our transactional speculative decoding protocol.

\begin{table}[!htbp]
\centering\footnotesize
\setlength{\tabcolsep}{4.5pt}
\caption{Complete logical continuation state required for exact snapshotting and multi-turn resumption.}
\label{tab:streaming-state}
\begin{tabularx}{\linewidth}{@{}p{.22\linewidth}YY@{}}
\toprule
State component & Stored tensors & Continuation \& snapshotting invariant\\
\midrule
GDN recurrent state & Recurrent matrices ($32\times 128\times 128$) and \texttt{conv1d} buffers ($8{,}192\times 4$) across 24 layers & FP32 updates; stored in BF16 (native CUDA) or FP32 (portable / external adapters).\\
\addlinespace[2pt]
Local SWA ring & Preceding $W-1=1{,}023$ KV vectors, validity mask, and physical ring phase & Materialized in chronological order when serializing across ring phases.\\
\addlinespace[2pt]
Committed RMA bank & Selected BF16 KV ($K=1{,}024$), FP32 scores, and INT32 source indices & Read-only throughout block $b(t)$; updated atomically at logical $C=256$ boundaries.\\
\addlinespace[2pt]
Pending RMA buffer & Uncommitted intra-block BF16 KV ($C=256$), FP32 scores, and occupancy \texttt{count} & Persists across prefill chunks; elided ($8.00\,\mathrm{MiB}$ saved) at aligned $\texttt{count}=0$ checkpoints.\\
\addlinespace[2pt]
Progress \& RoPE state & Cumulative valid token count \texttt{total}, next 1D/3D MRoPE coordinates, and slot index & Advances monotonically on valid tokens; left-padding tokens are masked out.\\
\bottomrule
\end{tabularx}
\end{table}

\begin{algorithm}[!htbp]
\caption{Causal per-token state transition in one $(\mathrm{SWA}\parallel\mathrm{RMA})$ decoder layer}
\label{alg:anchor-update}
\small
\begin{algorithmic}[1]
\Require Hidden state $h_t\in\mathbb R^D$, valid-token ordinal $t$, rotary coordinates $\mathbf p_t$
\Require Local SWA ring $\mathcal L$, committed bank $\mathcal M$, pending buffer $\mathcal C$ ($W=1{,}024, K=1{,}024, C=256$)
\State $u_t\gets\mathrm{Norm}_{\mathrm{mem}}(h_t)$
\State $m_t\gets\mathrm{ReadAndGate}(u_t,\mathbf p_t,\mathcal M)$ \Comment{Reads $\mathcal M_{b(t)}$ with null slot and signed gate}
\State $w_t\gets\mathrm{Writer}(u_t)$;\quad $(k_t,v_t)\gets\mathrm{MemoryKV}(w_t,\mathbf p_t)$
\State $a_t\gets\mathrm{Admission}(u_t)$ \Comment{Four causal FP32 group scores}
\State $(\ell_t,\mathcal L)\gets\mathrm{LocalAttentionStep}(h_t,\mathbf p_t,\mathcal L;W)$
\State $z_t\gets h_t+\ell_t+m_t$;\quad $h_t^{\mathrm{out}}\gets z_t+\mathrm{MLP}(\mathrm{Norm}_{\mathrm{ffn}}(z_t))$
\State Append $\{(k_{t,g},v_{t,g},a_{t,g},t)\}_{g=1}^{4}$ to $\mathcal C$
\If{$|\mathcal C|=C$} \Comment{Logical block boundary ($t+1\equiv 0\pmod C$), invariant to prefill chunking}
  \For{$g=1,\ldots,4$}
    \State $\mathcal M_g\gets\operatorname{TopK}_{a_g}(\mathcal M_g\cup\mathcal C_g;K)$ \Comment{Descending score, earlier-position tie-break}
  \EndFor
  \State $\mathcal C\gets\varnothing$ \Comment{Updated bank becomes readable starting at token $t+1$}
\EndIf
\State \Return $h_t^{\mathrm{out}},\mathcal L,\mathcal M,\mathcal C$
\end{algorithmic}
\end{algorithm}

\begin{algorithm}[!htbp]
\caption{Our transactional speculative decoding step across GDN, SWA, and RMA commit boundaries}
\label{alg:speculative-decode}
\small
\begin{algorithmic}[1]
\Require Target model $F_\theta$, proposer $Q_\phi$, confirmed hybrid cache $\mathcal H_t$, last logits $\ell_t$, next position $\mathbf p_{t}$, draft budget $K_{\mathrm{draft}}$, PRNG $\mathcal G$ \Comment{Cap the draft by the remaining output budget}
\State $\mathcal S_t\gets\mathrm{SnapshotHybridCache}(\mathcal H_t,\ell_t,\mathbf p_t)$ \Comment{Elides $8\,\mathrm{MiB}$ pending RMA KV if $t\equiv 0\pmod C$}
\State $\mathcal H_{\mathrm{ver}}\gets\mathrm{RestoreHybridCache}(\mathcal S_t)$
\State $(\hat y_{1:K_{\mathrm{draft}}}, q_{1:K_{\mathrm{draft}}})\gets Q_\phi.\mathrm{Propose}(y_{<t}, K_{\mathrm{draft}}, \mathcal G)$
\State $\ell^{\mathrm{ver}}_{1:K_{\mathrm{draft}}}\gets F_\theta\bigl(\hat y_{1:K_{\mathrm{draft}}}, \mathbf p_t + (0,\ldots,K_{\mathrm{draft}}-1), \mathcal H_{\mathrm{ver}}\bigr)$ \Comment{Runs causal RMA commits if $t+i\equiv 0\pmod C$}
\State $E\gets [\,]$;\quad $\mathrm{all\_acc}\gets\mathrm{true}$
\For{$i=1,\ldots,K_{\mathrm{draft}}$}
  \State Form target distribution $p_i$ from $(\ell_t\text{ if }i=1\text{ else }\ell^{\mathrm{ver}}_{i-1})$ with presence penalty over $y_{\mathrm{gen}}\Vert E$
  \State Draw $u\sim\mathrm{Uniform}(0,1;\mathcal G)$ \Comment{PRNG $\mathcal G$ advances monotonically; never rolled back}
  \If{$u < \min\bigl(1, p_i(\hat y_i)/q_i(\hat y_i)\bigr)$}
    \State Append $\hat y_i$ to $E$;\quad \textbf{if} $\hat y_i\in\mathrm{EOS}$ \textbf{then} $\mathrm{all\_acc}\gets\mathrm{false}$;\ \textbf{break}
  \Else
    \State $\mathrm{all\_acc}\gets\mathrm{false}$;\quad Sample $y^{\mathrm{corr}}\sim \mathrm{Normalize}(\max(0,p_i-q_i);\mathcal G)$;\quad Append $y^{\mathrm{corr}}$ to $E$;\quad \textbf{break}
  \EndIf
\EndFor
\If{$\mathrm{all\_acc}$ and remaining token budget $>K_{\mathrm{draft}}$}
  \State Sample bonus token $y^{\mathrm{bonus}}\sim p_{K_{\mathrm{draft}}+1}(\ell^{\mathrm{ver}}_{K_{\mathrm{draft}}};\mathcal G)$ and append to $E$
\EndIf
\State Truncate $E$ at the first stop event, including its triggering token
\State $r\gets |E|-\mathbf{1}\{\text{last token triggers EOS or a stop condition}\}$
\If{$\mathrm{all\_acc}$ and no stop event}
  \State $(\mathcal H,\ell)\gets(\mathcal H_{\rm ver},\ell^{\rm ver}_{K_{\rm draft}})$
  \If{$r>K_{\rm draft}$}
    \State Advance $(\mathcal H,\ell)$ with the bonus token
  \EndIf
\Else
  \State Restore $(\mathcal H,\ell)$ from $\mathcal S_t$
  \State Advance $(\mathcal H,\ell)$ through the first $r$ tokens of $E$ in order
\EndIf
\State \Return $E,\mathcal H,\ell,\mathbf p_t+r$
\end{algorithmic}
\end{algorithm}

%% file: audit_sections/appendix_d_h100_receipts.tex
\FloatBarrier
\section{Archived H100 Measurements and Published Baselines}
\label{app:h100-receipts}

\subsection{Our Independent H100 SXM Verification Ledger (\texttt{2026-12-02})}

The archived H100 measurements in Sections~\ref{sec:theory} and~\ref{sec:h100} were collected on a single Runpod \texttt{NVIDIA H100 80GB HBM3} ($81{,}559\,\mathrm{MiB}$, SM~9.0, \texttt{US-CA-2}, 16 vCPU / 251 GB RAM) with unquantized BF16 weights, BF16 local/anchor KV, $\mathrm{TP}=1$, and $1\mathrm{K}=1{,}024$ tokens. Native runs used \texttt{PyTorch 2.8.0+cu128}, CUDA~12.8, cuDNN~91002, Triton~3.4.0, \texttt{flash\_attn 2.8.3}, \texttt{causal\_conv1d 1.6.2.post1}, \texttt{tilelang 0.1.9}, and \texttt{fla-core 0.5.1}, with \texttt{runtime/model/inference\_kernels.py} SHA-256 \texttt{5329d864...be90fc2} for the audited fork. External adapter runs used \texttt{PyTorch 2.13.0+cu130}.

\emph{Timing conventions:} For throughput benchmarks, \emph{Decode TPS} divides generated tokens after each request's first output token by decode wall time (excluding prefill). \emph{Output TPS} divides generated output tokens by total generation wall time including prefill (prompt tokens are excluded from the numerator; model load, 256-token warmup, and tokenization are excluded). Table~\ref{tab:h100-ledger-full} records selected H100 observations across Phases~1--6, and Table~\ref{tab:backend-matrix} summarizes precision contracts and verified boundaries across all repository backends.

\begin{table}[!htbp]
\centering\footnotesize
\setlength{\tabcolsep}{4pt}
\caption{Selected archived H100 measurements. The speculative timer uses all emitted tokens for its cost comparison. Pipeline counts indicate completed cases.}
\label{tab:h100-ledger-full}
\begin{tabularx}{\linewidth}{@{}l>{\raggedright\arraybackslash}p{.24\linewidth}Y@{}}
\toprule
Phase & Sub-experiment & Verified H100 SXM measurement / receipt\\
\midrule
Phase 1 & $B=1$ ($4\mathrm{K}+2\mathrm{K}$, 3 procs) & Output TPS: $201.871 / 205.864 / 205.040$ (med.\ $205.040$; med.\ decode $207.411$); $14.270\,\mathrm{GiB}$ alloc / $14.438\,\mathrm{GiB}$ res. 2-proc $4096+512$ SHA-256: \texttt{6214d6d2...5ffbfb9} (identical).\\
Phase 1 & $B=512$ ($4\mathrm{K}+2\mathrm{K}$, 3 procs) & Output TPS: $8029.830 / 8022.867 / 8026.025$ (med.\ $8{,}026.025$; decode $12{,}218.44$ on med.\ run, med.\ decode $12{,}216.63$); $63.578\,\mathrm{GiB}$ alloc / $66.230\,\mathrm{GiB}$ res; $5{,}317{,}853{,}184\,\mathrm{B}$ ($4.95\,\mathrm{GiB}$) shared weights ($216$ checks). 2-proc $1024+256$ ($131{,}072$ tok) SHA-256: \texttt{528d116e...ca659bd} (identical).\\
Phase 1 & $B=1$ ($128\mathrm{K}+4\mathrm{K}$) & Output $180.970\,\mathrm{tok/s}$, decode $208.540\,\mathrm{tok/s}$, $\mathrm{TTFT}=2.997\,\mathrm{s}$, $16.000\,\mathrm{GiB}$ alloc / $16.529\,\mathrm{GiB}$ res.\\
Phase 1 & $B=32$ refill (64 prompts) & Output $1{,}098.303\,\mathrm{tok/s}$, decode $1{,}548.284\,\mathrm{tok/s}$, $32$ refilled, $64$ committed groups, $18.314\,\mathrm{GiB}$ alloc / $18.889\,\mathrm{GiB}$ res.\\
\addlinespace[2pt]
Phase 2 & 4 workload modes ($B=8$) & $2\mathrm{K}+512$: \texttt{fixed\_shared} $1{,}139.00/1{,}167.00$ ($14.40\,\mathrm{GiB}$); \texttt{unique\_prompts} $1{,}065.05/1{,}171.77$ ($16.68\,\mathrm{GiB}$); \texttt{natural\_stop} $399.25/429.14$ ($1{,}941$ gen); \texttt{mixed\_length} $335.97/514.24$ ($8$ refilled, $3{,}576$ gen).\\
\addlinespace[2pt]
Phase 3 & Triton \& P1--P2 parity & \texttt{capacity\_aware} BF16 max diff: prefill $0.0156$, decode $0.0312$; \texttt{two\_hop\_enabled} single commit (\texttt{total == 517}); \texttt{identity} writer packed diff $0.00000$; \texttt{early\_window\_late\_anchor} $72.00\,\mathrm{MiB}$ verified.\\
\addlinespace[2pt]
Phase 4 & Prefix cache (API + HTTP) & 4-turn $B=1$: $3/3$ hits ($15.51\,\mathrm{GiB}$ peak). HTTP/SSE ($1{,}632$ prompt tok, $145$ gen): $6.1043\,\mathrm{s}\to 4.8438\,\mathrm{s}$ ($1.26\times$; SSE $4.4543\,\mathrm{s}$ with \texttt{[DONE]} and identical \texttt{391} answer).\\
Phase 4 & Speculation ($k=3$) & $9.471$ s / 99 tokens vs.\ $7.142$ s / 189 ordinary tokens. Accepted $32/94$ evaluated ($32/201$ proposed). Decode cost $87.81$ vs.\ $37.40$ ms/token. Five fast commits. Managed workspace $223{,}398{,}300$ B, CUDA peak increment $327{,}380{,}992$ B. Matched-length speedup unset.\\
\addlinespace[2pt]
Phase 5 & Completed / scheduled & \texttt{stress} $16/16$ (all 7 tracks $1.0$, hallucination $0.0$); \texttt{text} $12/12$ (\texttt{IFEval} $1.0$, \texttt{LCBv6} $1.0$, \texttt{AIME2025} $0.5$); \texttt{memory} $2/2$ ($0.75$); \texttt{vision} $4/4$ (\texttt{chartqa} $1.0$, \texttt{ai2d} $0.5$; required \texttt{torchvision==0.23.0+cu128}).\\
\addlinespace[2pt]
Phase 6 & vLLM \& SGLang adapters & PyPI \texttt{vllm 0.28/0.29}: upstream \texttt{Qwen3\_5ForCausalLM} \texttt{FULL\_DECODE\_ONLY} divergence also seen without RMA; standalone \texttt{EdgeRockMemory} SM90 graph + \texttt{PAD\_SLOT\_ID=-1} $0.0$ diff (\texttt{slot\_totals=[0,301,301,301,0]}); \texttt{-\/-enforce-eager} $100\%$ greedy parity ($B=1/3/8$). SGLang \texttt{0.5.20}: decode graphs (\texttt{1 2 4}, \texttt{fa3}) $100\%$ greedy parity ($B=1$ $2.859\,\mathrm{s}$, $B=3\to 4$, $8$-way $9.72/19.13\,\mathrm{s}$) with \texttt{SGLANG\_ENABLE\_JIT\_DEEPGEMM=0}.\\
\bottomrule
\end{tabularx}
\end{table}

\begin{table}[!htbp]
\centering\footnotesize
\setlength{\tabcolsep}{4.5pt}
\caption{Audited precision contracts, Tier-3 persistent state sizes, and verified serving boundaries across all backends.}
\label{tab:backend-matrix}
\begin{tabularx}{\linewidth}{@{}>{\raggedright\arraybackslash}p{.22\linewidth}>{\raggedright\arraybackslash}p{.23\linewidth}rY@{}}
\toprule
Execution path & Weights / KV / GDN state & Tier-3 / seq & Verified capabilities \& constraints\\
\midrule
Native \texttt{cuda} (\texttt{fast} / \texttt{reference}) & BF16 / BF16 / BF16 (\texttt{bf16\_non\_anchor}, FP32 upd.) & 97.76\,MiB & Hopper SM90; 4 workload modes; $B=1$ prefix snapshot cache \& $n$-gram transactional speculation\\
\addlinespace[2pt]
Native \texttt{torch} (CUDA / CPU) & BF16 or FP32 / same / FP32 & 121.76\,MiB (BF16 KV) & Portable CPU/GPU; 1,024-token chunked prefill; all diagnostic, ablation, training, and P1--P2 extension paths\\
\addlinespace[2pt]
\texttt{vllm\_edgerock} / \texttt{sglang\_models} & BF16 / BF16 / FP32 (\texttt{mamba\_ssm\_dtype}) & $\approx 121.76$\,MiB & Continuous batching ($\mathrm{TP}=1$); heterogeneous $K_l$ under uniform $W_l$; prefix/radix cache and speculation disabled; PyPI \texttt{vllm 0.28/0.29} tested with \texttt{-\/-enforce-eager}; SGLang \texttt{0.5.20} verified with decode CUDA Graphs\\
\bottomrule
\end{tabularx}
\end{table}

\subsection{Summary of Cited Upstream Baseline Figures (Ji et al., 2026)}

For reader convenience when interpreting our re-analyses in Sections~\ref{sec:capability-diagnostics} and~\ref{sec:h100}, Table~\ref{tab:cited-upstream} compiles the headline upstream numbers reported by Ji et al.~\cite{ji2026edgerock} alongside our scope distinction. All entries in Table~\ref{tab:cited-upstream} are strictly attributed to the original technical report and were not re-run across 28 external models in this study.

\begin{table}[!htbp]
\centering\footnotesize
\setlength{\tabcolsep}{4.5pt}
\caption{Key upstream baseline results reported by Ji et al.~\cite{ji2026edgerock} (cited for context; not re-measured in our fork).}
\label{tab:cited-upstream}
\begin{tabularx}{\linewidth}{@{}lYY@{}}
\toprule
Evaluation dimension & Reported upstream figure (Ji et al.~\cite{ji2026edgerock}) & Role in our independent audit\\
\midrule
AIME 2024--2026 (pass@1) & EdgeRock-4B $82.9\%$ vs.\ Qwen3.5-4B $86.1\%$ ($96.3\%$ ratio); 16 bounded-state peers $\le 18.8\%$ & Establishes bounded-state math viability motivating our formal analysis\\
29 text benchmarks (mean) & EdgeRock-4B $77.2\%$ vs.\ Qwen3.5-4B $79.7\%$ ($-2.5$\,pp) & Stratified in Section~\ref{sec:reanalysis} into 8 gains vs.\ 21 regressions across five descriptive groups\\
6 single-image VQA tasks & EdgeRock-4B $84.9\%$ vs.\ Qwen3.5-4B $89.1\%$ ($95.3\%$ ratio) & Baseline multimodal reference; motivates our \texttt{multimodal\_slot\_competition} track\\
Distant memory (16K--130{,}000 input tokens) &
EdgeRock-4B, RMA on vs.\ off at inference:
$964/1{,}024$ ($94.1\%$) vs.\ $4/1{,}024$ ($0.4\%$) correct queries &
All four answers correct in $205/256$ vs.\ $0/256$ contexts.
This tests dependence on the eight RMA modules in the adapted checkpoint.\\
Historical Hopper sweep & $12{,}124$ vs.\ $1{,}889$ output tok/s ($6.42\times$, $32\mathrm{K}+32\mathrm{K}$, $B=512$ vs.\ $64$, \texttt{k=8}) & Contextualized by our $3.39\times$ comparison across workloads (Section~\ref{sec:h100-workloads})\\
Upstream H800 qual.\ (\texttt{2026-10-18}) & $B=1$: $210.726$ output tok/s ($14.270\,\mathrm{GiB}$); $B=512$: $8{,}217.190$ ($63.548\,\mathrm{GiB}$) & Compared with a separate run on H100 SXM ($205.040$ / $8{,}026.025$ output tok/s, Section~\ref{sec:h100-qual})\\
\bottomrule
\end{tabularx}
\end{table}